\documentclass[mlmain]{jmlr}

\jmlrproceedings{PMLR}{Proceedings of Machine Learning Research}

\usepackage{booktabs}
\usepackage{amsfonts}
\usepackage{alphalph}
\usepackage{placeins}

\jmlrvolume{}
\firstpageno{1}
\editors{}
\jmlryear{2026}
\jmlrworkshop{Symmetry and Geometry in Neural Representations}

\newcommand{\src}[1]{}
\title[Auditing Geometric Change in Grokking]{Auditing Geometric Change in Grokking: Centroid Configuration versus Within-Class Geometry}

\author{\Name{Felix Baastad Berg} \Email{felix.berg25@imperial.ac.uk}\\
 \addr Department of Computing, Imperial College London, United Kingdom
 \AND
 \Name{Ulrik Unneberg} \Email{ulrikunneberg@fas.harvard.edu}\\
 \addr School of Engineering and Applied Sciences, Harvard University, USA}

\begin{document}
\maketitle

\begin{abstract}
Geometric statistics often change when networks grok, but a global measurement does not show
whether the classes moved apart or the geometry within classes changed. We separate these effects
by writing each activation as a class centroid (the class mean) plus a within-class residual, then
intervening on and recombining the two components: we move only the centroids while keeping every
residual fixed (the centroid intervention), and we combine centroids from one training checkpoint
with residuals from another (checkpoint recombination).
In nine $\mathbb{Z}_{23}$-addition MLPs, changing only the class-centroid configuration moves the
finite-sample MST-based PH-dimension estimate by a factor of $3.0$ from collapsed to trained
centroids and $10.4$ across the whole intervention sweep. TwoNN, in contrast, becomes invariant
once the neighbours it uses lie within classes. Checkpoint recombination gives the same
qualitative contrast over training: in every seed, the centroid contribution to PH-dimension
exceeds the residual contribution under the symmetric endpoint allocation, whereas TwoNN is
residual-dominated. Exact numerical shares depend on how the factor interaction is divided. The
difference follows from estimator support: TwoNN is local, while the MST keeps cross-class
connectors. A modular-division Transformer shows that the attribution also depends on the chosen
training interval.
\end{abstract}

\section{Introduction}
\label{sec:intro}

Grokking is the phenomenon in which a network generalises long after fitting its training
data~\citep{power2022grokking}. Recent grokking studies track the transition with geometric
statistics of the network's activations: intrinsic-dimension
estimators~\citep{brown2022intrinsic,beyondnc2026}, spectral entropy~\citep{specentropy2026},
and maximum $H_1$ persistence of token-embedding geometry~\citep{monod2026topological}; related
accounts study structured embeddings~\citep{liu2022towards} and Jacobian alignment through
per-input ``centroids''~\citep{walker2025grokalign}, a different object from our class means. These
statistics change sharply around generalisation, and the change is commonly read as the
emergence of a simpler or more structured representation.

That reading is ambiguous on these tasks, because the representation also organises by output
class as the network generalises. Write each activation as its class centroid plus a residual,
\[
x_i \;=\; \mu_{y_i} + r_i ,
\]
where $\mu_{y_i}$ is the mean activation of class $y_i$. In simple terms, we ask whether a geometric
statistic changes because the class clusters move relative to one another, or because the geometry
inside each class changes. Two kinds of geometric change then
occur over training. The class centroids $\mu_k$ separate, a change related to the
between-class component of neural collapse~\citep{papyan2020prevalence}, while the residual
clouds $r_i$ also evolve, and a global statistic can respond to either.

That question is distinct from calibration. \citet{brown2022intrinsic} measure the TwoNN
intrinsic dimension of last-layer activations during modular-division grokking, observe a
decline at the transition, and read it as the model finding a simpler representation.
\citet{rethinkingid2026} argue that activation-ID estimates need not track any true manifold
dimension, in particular on unions of manifolds. Calibration concerns whether a statistic's
numerical level means what its name suggests; attribution concerns which factor moved it, and a
well-calibrated estimator can still be moved entirely by the centroid configuration.

That dimension estimators respond to clustered mixtures is
known~\citep{campadelli2015,camastra2016,rethinkingid2026}. The audit matters here in particular
because on group tasks generic class separation co-emerges with learned group structure, so a
statistic can appear to track the group while measuring only separation.

This paper contributes:
\begin{enumerate}\itemsep1pt
\item an exact intervention and a checkpoint recombination that separate class-centroid
  configuration from within-class residual geometry (\S\ref{sec:interv}--\S\ref{sec:shapley});
\item a support argument for why TwoNN becomes invariant after class containment while
  PH-dimension stays centroid-sensitive (\S\ref{sec:why});
\item transfer tests and a Transformer boundary case showing that the attribution depends on the
  representation and the training interval (\S\ref{sec:shapley}).
\end{enumerate}

\section{Setting}
\label{sec:setup}

\paragraph{Experiments.} The \emph{primary experiment} is $\mathbb{Z}_{23}$ addition learned by
an MLP with two hidden layers of width 200, trained full-batch with AdamW on 80\% of the
$23 \times 23$ input grid. The analysis uses one full-batch run for each of the nine distinct
seeds with the required checkpoints; batch-size variants and duplicate reruns of the same seed
are not treated as independent runs. All nine grok. It is the corpus's original configuration and
the only cell with a complete five-checkpoint recombination grid for every seed
(Appendix~\ref{app:spec}). Two further
MLP experiments ($S_4$ composition, $\mathbb{Z}_{59}$ addition) and a modular-division Transformer
test transfer across tasks and architectures. A run counts as grokked when its final test accuracy reaches $0.9$,
the final value being the mean over the last five checkpoints; $t_{\text{grok}}$ is the first
checkpoint at which test accuracy reaches half that value.

\paragraph{Representation.} Measurements use pre-logit activations on the \emph{complete input
grid}: for the primary experiment all $23 \times 23$ input pairs, giving $n = 529$ points in
$\mathbb{R}^{200}$, $K = 23$ classes and exactly $m = 23$ points per class, held-out inputs
included, in an input ordering fixed across checkpoints and across every counterfactual cloud.
The Transformer experiment uses the residual stream leaving the second and final block, before
the final LayerNorm, at the answer-token position: a $7916 \times 128$ tensor on the complete
validation set, where $m \approx 82$. PH-dimension fits subsamples only up to 1000 points there,
under the same frozen schedule and random stream for every real and counterfactual cloud in that
comparison (Appendix~\ref{app:brown}). These clouds start unorganised and end strongly clustered.
On the nine primary seeds the median label silhouette against true classes moves from $-0.036$ at
initialisation to $+0.554$ at convergence (seed ranges $[-0.039, -0.034]$ and $[0.534, 0.598]$).
Bracketed intervals are seed minima and maxima unless named otherwise.

\paragraph{Estimators.} Two families recur; definitions are in Appendix~\ref{app:estimators}.
\emph{Fixed-neighbour} estimators compute each point's contribution from a fixed number of
nearest neighbours: TwoNN~\citep{facco2017estimating}, which fits the distribution of each
point's second-to-first neighbour distance ratio, together with
MLE-ID~\citep{levina2004maximum} and GRIDE~\citep{gride2022}, whose neighbourhood orders are
defined in Appendix~\ref{app:estimators}. \emph{Global-support} statistics use structure
spanning the whole cloud. The one we use throughout is the finite-sample MST-scaling PH-dimension
estimate, which reads a dimension off the growth of minimum-spanning-tree (MST) edge sums
$E(n) = \sum_{e \in \mathrm{MST}} |e|$ over subsamples of size $n$; we call it PH-dimension below.
The name comes from persistent homology: MST edge lengths are the death times of 0-dimensional
Vietoris--Rips features, so $E(n)$ is their total persistence. It serves as the global-support
contrast to the local estimators; each MST on $n \leq 1000$ subsampled points costs $O(n^2)$.
\citet{birdal2021intrinsic} introduce this estimator on optimisation
trajectories; applied here to activation clouds it is a geometric statistic of the
representation. All distances are
Euclidean in the recorded activation coordinates, and every cloud is centred and divided by its
root-mean-square distance to the grand mean (trace normalisation), a global scale to which both
estimators are invariant. The audit is therefore metric- and
coordinate-specific; the invariance checks do not cover compensated diagonal rescalings of hidden
units.

\section{The centroid intervention}
\label{sec:e1}\label{sec:interv}

Using converged activations, we vary class arrangement while holding residual geometry fixed.

\paragraph{Construction.} Take the converged activations of one run and rescale only the
centroid part of each point about the grand mean $\mu$:
\begin{equation}
x_i(\alpha) \;=\; \mu + \alpha\,(\mu_{y_i} - \mu) + (x_i - \mu_{y_i}) .
\label{eq:interv}
\end{equation}
At $\alpha = 1$ this returns the recorded converged representation exactly. The other values are
counterfactual: $\alpha = 0$ collapses all centroids onto the grand mean, and $\alpha > 1$ pushes
the classes apart. Every residual is untouched, so before normalization
$\|x_i(\alpha) - x_j(\alpha)\| = \|x_i - x_j\|$ for any two same-class points at every $\alpha$,
and each measured cloud is then divided by one cloud-specific global scale, which multiplies all
of those distances by a single common factor. The construction therefore preserves the complete
within-class metric geometry up to a global scale, so a scale-invariant estimator sees no
within-class change. Both halves hold to numerical precision (Appendix~\ref{app:exact}).

\begin{figure}[tb]
\centering
\includegraphics[width=\textwidth]{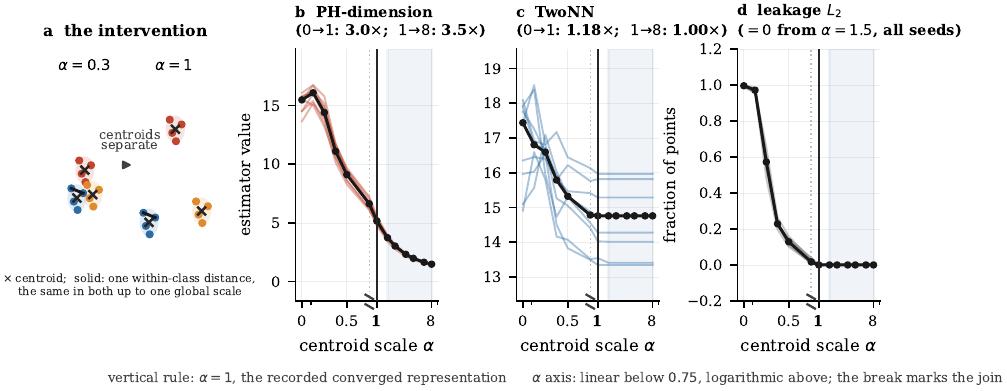}
\caption{\textbf{Varying class arrangement at fixed residual geometry.} \textbf{(a)} The
construction, drawn on three illustrative classes: centroids ($\times$) are rescaled about the
grand mean and residuals are carried along unchanged, so a within-class distance (solid segment)
is the same in both states up to one global scale. The two $\alpha$ shown are illustrative, not
measured. \textbf{(b--d)} The sweep on real converged activations, complete input grid, nine
primary seeds (thin) and their median (black). Only $\alpha = 1$ is a recorded representation;
every other $\alpha$ is a counterfactual state the network never produced. Shading marks
$\alpha \geq 1.5$, the smallest swept value at which $L_2 = 0$ in \emph{every} seed. Annotations
give the ratio of the seed medians over each segment.
\src{RESULTS\_v6\_4/fullgrid\_sweep.csv}}
\label{fig:interv}
\end{figure}

\paragraph{Result.} Class arrangement alone moves PH-dimension by an order of magnitude while
TwoNN barely responds (Figure~\ref{fig:interv}). From the collapsed configuration to the recorded
one, $\alpha = 0 \to 1$, PH-dimension falls from $15.5$ to $5.2$, a factor of $3.0$ (per-seed
$2.7$--$3.3$), and TwoNN from $17.4$ to $14.8$, a factor of $1.18$ ($1.02$--$1.28$). Separating
the classes further, $\alpha = 1 \to 8$, moves PH-dimension by another factor of $3.5$
($3.2$--$3.7$) to $1.5$, while TwoNN's median does not move at all: its fold is $1.000$, and the
largest per-seed change anywhere above $\alpha = 1$ is $0.97\%$, in the three seeds that still
have a point with a cross-class neighbour there. Over the whole counterfactual sweep,
$\alpha = 0 \to 8$, the two folds are $10.4\times$ and $1.18\times$ (ratios of seed medians;
medians of per-seed ratios differ by at most $0.06$; full battery in
Appendix~\ref{app:e1full}).

From $\alpha = 1.5$, every point's first two neighbours remain in its class in every seed. TwoNN
is then numerically constant, moving by at most $3 \times 10^{-6}$ estimator units, while
PH-dimension continues to fall, by a further factor of $2.4$--$2.6$; \S\ref{sec:why} explains
why.

\section{Attributing the observed training change}
\label{sec:shapley}

\begin{figure}[tb]
\centering
\includegraphics[width=\textwidth]{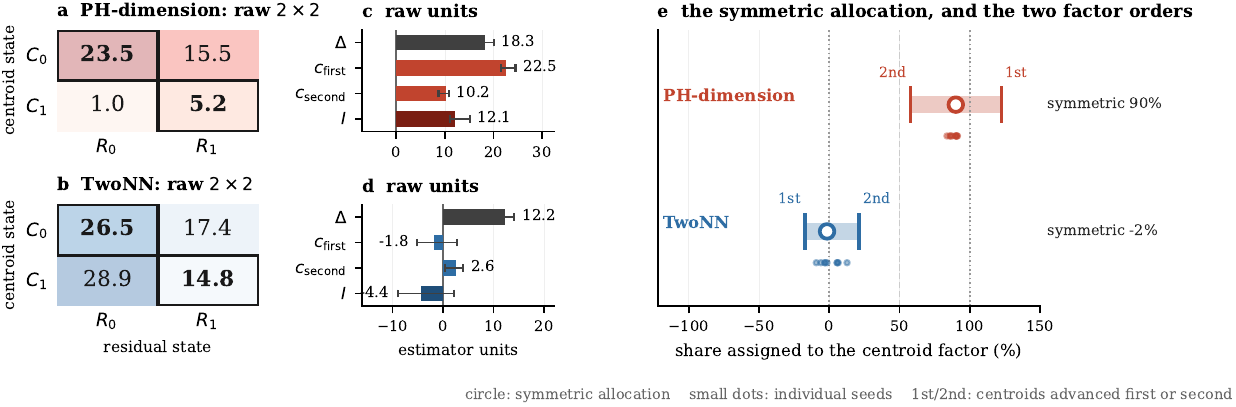}
\caption{\textbf{The raw endpoint evidence, and how it is divided.} Nine primary seeds,
complete input grid, initialisation to convergence. \textbf{(a, b)} The four recombination cells per estimator;
outlined diagonal cells are the network's own recorded states, off-diagonal cells are
counterfactual. \textbf{(c, d)} Panels c and d show the diagonal change $\Delta$, the centroid
contribution under each factor order ($c_{\mathrm{first}}$, $c_{\mathrm{second}}$), and their
interaction $I$, in raw estimator units. \textbf{(e)} The symmetric allocation (open circle) and
the two factor orders. Bars and circles are medians of per-seed values, so they need not equal
arithmetic on the cell medians; whiskers and dots give the seed range. Under the symmetric endpoint allocation, centroid contributions are larger for
PH-dimension and residual contributions are larger for TwoNN in every seed; the two endpoint
factor orders need not preserve a centroid majority.
\src{RESULTS\_v6\_8/endpoint\_interaction.csv}}
\label{fig:shap}
\end{figure}

\paragraph{Checkpoint recombination.} The intervention above asks what an estimator can respond
to. Checkpoint recombination now asks which type of change actually accounts for the estimator's
movement during training. From two checkpoints $s$ and $t$ of the same run, build a
hybrid cloud with centroids from $s$ and residuals from $t$:
\begin{equation}
\tilde{x}_i \;=\; \mu_{y_i,s} + \big(x_{i,t} - \mu_{y_i,t}\big) .
\label{eq:recomb}
\end{equation}
With $s$ and $t$ each set to the initial or the converged checkpoint this gives a
$2 \times 2$ table of clouds whose diagonal is the network's real start and end states; the
diagonal reproduces the real checkpoint statistic to $4 \times 10^{-7}$
(Appendix~\ref{app:exact}). These four cells are the primary endpoint evidence, and
Figure~\ref{fig:shap}a,b shows them for both estimators as medians over the nine seeds.

They already separate the two estimators. For PH-dimension, advancing the centroids alone takes
the estimate almost to its floor ($23.5 \to 1.0$) while advancing the residuals alone moves it
much less ($23.5 \to 15.5$). For TwoNN, advancing the centroids alone \emph{raises} it
($26.5 \to 28.9$) and advancing the residuals alone carries almost the whole fall.

\paragraph{The symmetric allocation.} Write $f(C,R)$ for the estimator on the cloud with centroid
state $C$ and residual state $R$, where $0$ is the initial checkpoint and $1$ the converged one.
The diagonal change $\Delta = f(C_0,R_0) - f(C_1,R_1)$ is the statistic's own movement over
training, since both diagonal cells are recorded states. Advancing one factor
first and the other second gives two different contributions, so we average the two orders. The
\emph{symmetric two-factor Shapley allocation} is
\begin{equation}
\varphi_{\mathrm{centroid}} \;=\; \tfrac12\big[f(C_0,R_0) - f(C_1,R_0)\big]
                              + \tfrac12\big[f(C_0,R_1) - f(C_1,R_1)\big],
\label{eq:shapley}
\end{equation}
with $\varphi_{\mathrm{residual}}$ defined symmetrically, and the two sum exactly to $\Delta$.
This is an attribution under a chosen label-conditioned counterfactual factorisation. A share above 100\% or below 0 means one
factor moves the statistic against the net change.

\paragraph{Primary result.} In every primary seed, the centroid contribution to PH-dimension is
larger than the residual contribution. The median contributions are $16.5$ and $1.8$ estimator
units. Under the symmetric endpoint allocation this corresponds to a median centroid share of
90\% (seed range 84--91\%, Figure~\ref{fig:shap}). TwoNN has the opposite qualitative
attribution: its change is predominantly residual in every seed, with a symmetric centroid share
of $-2\%$ (seeds $-9$ to $+13\%$) against a diagonal change of $12.2$ units.

The PH-dimension interaction is substantial. The signed interaction
$I = f(C_0,R_0) - f(C_1,R_0) - f(C_0,R_1) + f(C_1,R_1)$ is $12.1$ estimator units per seed
(seeds $11.1$--$15.1$) against a diagonal change of $18.3$, so $I/\Delta = 0.66$. The two orders
therefore give materially different percentages, with medians of 123\% and 58\%
(Appendix~\ref{app:shapley}). The 90\% figure is a descriptive allocation under the symmetric
endpoint convention rather than a uniquely identified physical fraction.

A four-segment allocation changes the numerical shares but preserves the qualitative
centroid/residual contrast under the symmetric allocation in every primary seed
(Appendix~\ref{app:ckpt}). It also shows that most of the PH-dimension fall precedes
generalisation: a median $11.8$ of the $18.3$ units falls between initialisation and the
pre-grok checkpoint, and on the two segments after $t_{\text{grok}}$ the median centroid
contribution still exceeds the residual one (Table~\ref{tab:path}). The centroid factor carries
the growth of separation as well as arrangement: the ratio of the root-mean-square sizes of the
centroid and residual parts rises from $0.12$ at initialisation to a median $2.6$ at
convergence (Appendix~\ref{app:scaleratio}).

\paragraph{Replication.} The same qualitative contrast holds on both further MLP settings. The
$S_4$ experiment gives a centroid PH-dimension share of 89\% over its five grokked runs. The
$\mathbb{Z}_{59}$ replication is stratified by train fraction, and all three fractions agree:
centroid shares of 106\%, 103\% and 105\% at $0.4$, $0.6$ and $0.8$. TwoNN remains predominantly
residual in both settings, with centroid shares of $-13\%$ on $S_4$ and 33--37\% by fraction on
$\mathbb{Z}_{59}$, but it is less protected on $\mathbb{Z}_{59}$, where its class samples are
smaller and leakage is more common; three cells do not establish leakage as the sole cause
(Appendices~\ref{app:crosscell} and~\ref{app:crossleak}).

\begin{figure}[tb]
\centering
\includegraphics[width=\textwidth]{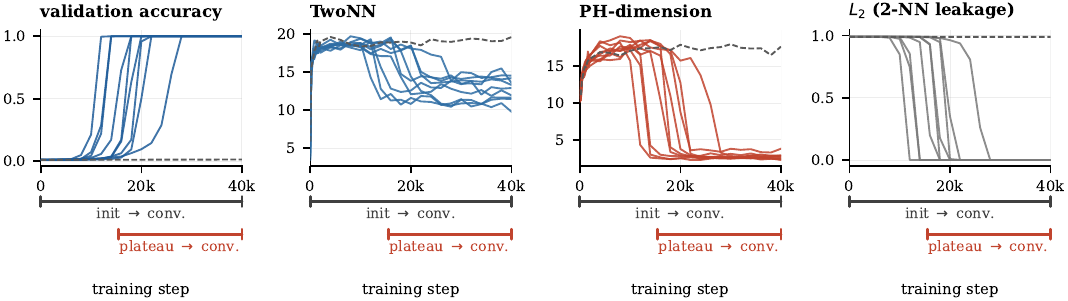}
\caption{\textbf{Why one statistic receives two attributions.} Modular-division Transformer, all
ten seeds, complete validation set; the dashed grey run is the seed that did not grok. TwoNN rises through memorisation
and falls at the transition, PH-dimension does the same and then collapses, and $L_2$ reaches
zero only after the transition. The brackets below each panel mark the two decomposed intervals:
over the full run the centroid factor carries PH-dimension's net change, and over the
plateau-to-convergence interval the residual factor carries it.
\src{RESULTS/brown\_transformer\_trajectories.csv, brown\_transformer\_plateau.csv}}
\label{fig:brown}
\end{figure}

\paragraph{Boundary case: modular-division Transformer.} The Transformer shows why an attribution
must name its training interval. Ten seeds were trained; nine grokked and one did not, and all
ten are reported. Over initialisation to convergence the centroid share of PH-dimension is 124\%
across the nine grokked seeds (seeds 109--156\%), matching the MLP result. The interval
\citet{brown2022intrinsic} report is a different one: from the memorisation plateau to
convergence (Figure~\ref{fig:brown}). TwoNN declines over that interval in every grokked seed, by
$2.9$ to $9.1$ units, and the decomposition assigns that decline to the residual factor under
either factor order and either documented implementation of \citet{brown2022intrinsic}'s
untrimmed fitting convention (Appendix~\ref{app:brown}), consistent with their reading.
PH-dimension's decline over the same interval is also predominantly residual (residual share
92\%, seeds 64--107\%), because PH-dimension is non-monotonic here: it rises during memorisation
and falls at the transition. The centroid factor carries the net change from initialisation, the
residual factor the fall from the plateau, so the same statistic receives opposite attributions
on the two intervals.

\section{Why estimator support matters}
\label{sec:why}\label{sec:frame}\label{sec:phase}

\begin{figure}[tb]
\centering
\includegraphics[width=\textwidth]{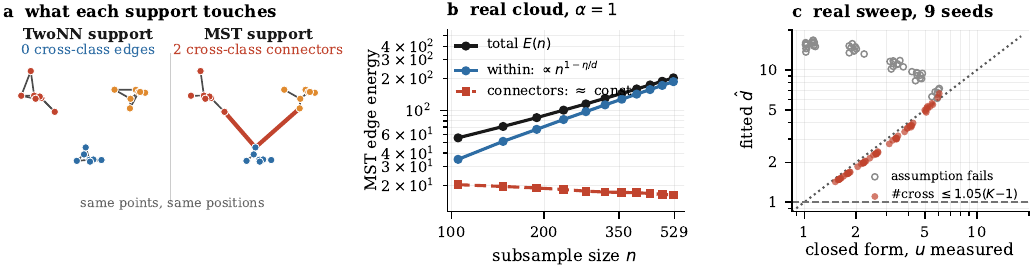}
\caption{\textbf{Why centroid motion can still move PH-dimension after TwoNN has stopped.}
\textbf{(a)} One separated labelled cloud drawn twice, same points in the same positions. TwoNN's
two nearest neighbours all lie inside a class, while the
global MST adds $K - 1$ cross-class connectors, the edges the
intervention lengthens. \textbf{(b)} The same split measured on the real converged activations (complete input
grid) at the recorded $\alpha = 1$, on the subsamples the estimator fits. \textbf{(c)} Fitted against
closed-form PH-dimension across the real sweep, nine seeds; filled points are states where the
cross-class edge count is within 5\% of $K - 1$ and the closed form applies.
\src{RESULTS\_v6\_8/real\_mst\_sweep.csv, real\_mst\_summary.csv}}
\label{fig:mech}
\end{figure}

The intervention exposes a support difference once the representation is class-separated. TwoNN
uses only its first two neighbours, whereas PH-dimension uses a spanning tree that retains
cross-class connectors (Figure~\ref{fig:mech}a). If a point's two neighbours stay in the same
class before and after the centroid move, every distance ratio TwoNN uses is unchanged, while
the connectors are exactly what the intervention lengthens.

\paragraph{A containment lemma.}\label{sec:prop}
Call $T$ a \emph{classwise similarity transformation} if it repositions each class rigidly while
rescaling all residuals by one common factor,
$T(x_i) = c_{y_i} + \lambda\,(x_i - \mu_{y_i})$ with arbitrary new centroids $c_k$ and
$\lambda > 0$, up to a global similarity; Equation~\ref{eq:interv} is the case
$c_k = \mu + \alpha(\mu_k - \mu)$, $\lambda = 1$. Let $L_q$ be the fraction of points whose $q$
nearest neighbours are not all in the point's own class.

\begin{quote}
\textbf{Lemma} (proof in Appendix~\ref{app:proof}). If $L_q = 0$ both before and after $T$,
then every point's $q$-nearest-neighbour set is preserved, all distances within it are scaled by
the common $\lambda$, and any statistic depending only on ratios of distances among each point
and its $q$ nearest neighbours is unchanged by $T$. TwoNN is the case $q = 2$; MLE-ID with $k$
neighbours is $q = k$; GRIDE at order $n_1$ is $q = 2n_1$.
\end{quote}

Both endpoints are required: a repositioning can move a point's neighbours out of its class, so
containment before the transformation alone does not suffice, and by symmetry neither does
containment after it. On the primary sweep $L_2$ reaches $0$ at $\alpha = 1$ in six of nine
seeds and by $\alpha = 1.5$ in all nine, which is why Figure~\ref{fig:interv} shades from $1.5$.
Where leakage is small but non-zero the estimate moves little here, by a median $0.09\%$ for
$L_2 \leq 0.01$, but leakage does not determine the movement, so we state no tolerance
(Appendix~\ref{app:leak}).

The lemma exactly explains TwoNN's invariance in the class-contained part of the intervention.
Because $L_2 = 1$ at initialisation, the containment condition fails there, so the
initialisation-to-convergence allocation of \S\ref{sec:shapley} remains an empirical result
(Appendix~\ref{app:crossleak}).

\paragraph{PH-dimension on separated classes.}\label{sec:mixture}
The containment result is exact. The MST calculation below is a finite-sample approximation for a
separated mixture. The estimator reads $\hat d = \eta/(1-s)$ from the slope $s$ of $\log E_\eta$
against $\log n$,
where $E_\eta(n)$ sums MST edge weights raised to $\eta = 1$ over $n$-point subsamples. On a
single spread-out cloud $E_\eta(n) \sim n^{1-\eta/d}$ by Steele's law and the estimator recovers
$d$. When the global MST contains each classwise MST together with $K - 1$ cross-class
connectors, its energy separates into a within-class term and a nearly constant connector term,
$E_\eta(n) \approx A\,n^{1-\eta/d} + B$. Writing $u = E_{\mathrm{between}}/E_{\mathrm{within}}$
and propagating through the estimator,
\[
\hat d \;\approx\; \frac{\eta\,(1 + u)}{u + \eta/d} ,
\qquad
\hat d \xrightarrow{\,u \to 0\,} d, \qquad
\hat d \xrightarrow{\,u \to \infty\,} \eta .
\]
A finite-sample reading of $\hat d = 1$ on a fully clustered cloud is therefore the value
$\eta$ itself rather than evidence of one-dimensional structure --- a statement about the
estimate from a finite subsample schedule, not about the asymptotic dimension of a disconnected
union. The real sweep ends at $1.49$.

The account assumes a separated mixture, and that assumption is measurable, so we check it
directly on the real clouds rather than only on synthetic ones. Splitting the MST of each swept
cloud into within-class and cross-class edges on the subsamples the estimator fits
(Figure~\ref{fig:mech}b, c), the cross-edge count equals $K-1$ to within 5\% for every
$\alpha \geq 1$ and the closed form tracks the fitted value to a median $-0.21$ estimator units
(seeds $-0.46$ to $+0.13$). Below $\alpha = 0.5$ the assumption fails: the classes overlap, the
MST needs 1.9 to 14.1 times $K-1$ cross-class edges, and the closed form does not apply
(Appendix~\ref{app:mixture}). Both the connector count and the estimator agreement are measured
from the same representations, so this is a quantitative consistency check in the measured
separated regime rather than an independent prediction. Raising GRIDE's order bridges the local
and cross-class regimes (Appendix~\ref{app:b1}).

\section{Discussion}
\label{sec:scope}\label{sec:disc}\label{sec:topo}\label{sec:thread}\label{sec:cond}\label{sec:within}

\paragraph{What the audit establishes.} The intervention shows that class-centroid configuration
can move PH-dimension even when within-class metric geometry is fixed; the recombination shows
that the centroid contribution is larger over the observed endpoint change in every primary
seed, while TwoNN is residual-dominated. Spatial support explains the difference: a contained
fixed-order estimator cannot see a classwise similarity, whereas an MST keeps $K-1$ cross-class
connectors that flatten its fitted slope. A global geometric decline on a labelled cloud
therefore does not by itself identify which factor moved.

\paragraph{Separation is not group correspondence.} At matched silhouette,
PH-dimension varies only from $2.95$ to $3.14$ across the tested centroid arrangements, so what it reads
is mainly separation. Permuting the class-to-centroid correspondence leaves PH-dimension
unchanged at $3.04$ while reducing the equivariance order parameter of \citet{symmetry2026}, the
fraction of the centroid Gram matrix's variance explained by the group difference $g^{-1}h$, from $1.00$ to $0.025$. Generic separation and class-to-group
correspondence are therefore distinct measurement targets in this control
(Appendix~\ref{app:dissoc}).

\paragraph{Limitations.} The conclusion concerns the audited pre-logit representation,
the true-class partition, the measured intervals, and the metric and coordinates fixed in
\S\ref{sec:setup}. At the first hidden layer, where the selected partition has
little geometric expression, the decomposition becomes unstable across seeds
(Appendix~\ref{app:layers}). Under a second fixed metric that standardises each coordinate,
PH-dimension is not estimable at initialisation, so the full-training result is established in
the raw recorded coordinates (Appendix~\ref{app:preproc}). Other label partitions define
different questions. The models are small
group-operation networks whose late representations become strongly class-clustered, and seed
ranges describe variation across training seeds of one configuration. The Transformer is a
documented close reimplementation of \citet{brown2022intrinsic} rather than their code
(Appendix~\ref{app:brown}).

\paragraph{Reporting rule.} For labelled representations with emerging class structure, before
reading a global geometric decline as compression, report the statistic, representation, metric,
label partition, points per class, support scale, and interval; measure leakage at the
estimator's neighbourhood scale; and test centroid sensitivity with Equation~\ref{eq:interv}.

\bibliography{refs}

﻿\appendix
\renewcommand{\thesection}{\AlphAlph{\value{section}}}
\makeatletter
\@ifundefined{theHsection}{}{\renewcommand{\theHsection}{appx.\arabic{section}}}
\makeatother
\newpage

\section{Related work and positioning}
\label{app:related}

\textbf{Work this paper responds to.} \citet{brown2022intrinsic} measure TwoNN intrinsic
dimension of last-layer activations during modular-division grokking, observe a drop at the
transition, and read it as the model finding a simpler representation. Theirs is the closest
measurement to ours: the lemma of \S\ref{sec:why} states when such a signal is protected from
centroid repositioning, and Appendix~\ref{app:brown} reproduces their later-interval decline and
assigns it to the within-class factor, consistent with their reading.
\citet{monod2026topological} compute persistent homology on token-embedding rows and report a
sharp \emph{rise} in maximum $H_1$ persistence around generalisation; those rows are a different
object from the output-labelled activation clouds decomposed here and maximum $H_1$ persistence
is a different statistic from PH-dimension, so nothing measured here bears on that result.
\citet{ansuini2019intrinsic} established that last-hidden-layer intrinsic dimension predicts
test accuracy; \citet{beyondnc2026} analyse modular arithmetic specifically;
\citet{specentropy2026} report a leading spectral-entropy collapse; \citet{geomdr2026} reports
causal acceleration of grokking from a dimensionality regulariser. These are the measurements
whose interpretation the attribution rule of \S\ref{sec:shapley} concerns.

\textbf{Prior critiques of geometric measurement, and what is new here.}
\citet{rethinkingid2026} argue that common activation-ID estimates need not track true manifold
dimension, including on unions of manifolds, the structure \citet{brown2023union} verify for
image data --- a calibration question about a statistic's level,
where ours is the complementary attribution question about a measured change.
\citet{tan2024limitations} show persistent-homology generalisation measures are confounded by
hyperparameter variation in \emph{trajectory} space; we document a confound in
\emph{representation} space. Clustering sensitivity is known in the estimation
literature~\citep{campadelli2015,camastra2016} and has been linked to neural collapse outside
grokking~\citep{nrc2025,sakamoto2025,flatnessnc2025}; \citet{rubin2024droplets} model the
transition itself as clustering, \citet{truong2026audit} audits measurement validity in a way
consistent with our results, and \citet{geoinfo2026} reach a parallel conclusion from the
information-theoretic side. What we add is the audit itself: exact isolation of the centroid
factor on trained representations, an attribution that retains the factor interaction, and a
measurable containment condition.

\textbf{PH-dimension's origin.} \citet{birdal2021intrinsic} introduce the MST-scaling estimator
on optimisation trajectories, where it supports a generalisation bound. Applied here to
activation clouds it is a geometric statistic of the representation; that theory is not carried
over with it, and none of our claims depend on it.

\textbf{Why these statistics read as symmetry progress measures.} On group-structured tasks the
class clustering that arrangement-sensitive statistics respond to co-emerges with the group's
representation geometry, since the equivariance order parameter of \citet{symmetry2026} rises
along with clustering on these runs, so a statistic tracking clustering will appear to track the
group structure itself; Appendix~\ref{app:dissoc} separates the two.
\citet{nanda2023progress}, \citet{chughtai2023toy} and \citet{manifolds2025} showed the learned
representation to be a few-frequency Fourier structure, and \citet{flatnessnc2025} show neural
collapse can precede generalisation without driving it. \citet{liu2022towards} tie generalisation on these tasks to structured embeddings
predicted by an effective theory, a representation account rather than a measurement audit.
\citet{walker2025grokalign} characterise grokking through the alignment of a network's input
Jacobians with the training data and track it with \emph{centroid alignment}. Their centroid
is a per-input summary of the Jacobian, the centroid of the linear region containing that input,
whereas ours is the mean activation of an output class; the two analyses ask different questions
and use different objects, but both read grokking through a notion of centroid geometry. Omnigrok~\citep{liu2022omnigrok} studies grokking through weight norm rather than a
geometric statistic of the representation, so it lies outside the practice analysed here.

\section{Experimental setup and measurement definitions}
\label{app:setup}

\subsection{Primary experiment: exact specification}
\label{app:spec}

Everything needed to identify the networks behind the headline claim, without consulting a
result file.

\begin{center}\small
\begin{tabular}{@{}l p{0.66\textwidth}@{}}
\toprule
task & modular addition on $\mathbb{Z}_{23}$, $y = (a + b) \bmod 23$ \\
input encoding & $x = [\mathrm{onehot}(a), \mathrm{onehot}(b)] \in \mathbb{R}^{46}$ \\
complete input grid & all $23 \times 23 = 529$ ordered pairs; 23 classes, 23 points per class \\
train split & train fraction $0.8$: a permutation of the 529 pairs, seeded by the run seed for
 seeds 0--4 and by a fixed split seed of 777 for seeds 10--13; first 423 for training, remaining
 106 held out \\
architecture & MLP, two hidden layers of width 200, no biases, ReLU \\
representation & the pre-logit layer: the second hidden layer's post-activation output, with
 no normalisation; Euclidean metric in the recorded coordinates \\
training & AdamW, lr $10^{-2}$, weight decay $0.03$, $\varepsilon = 10^{-25}$, stablemax
 cross-entropy, full batch, 50{,}000 epochs, 251 checkpoints retained per run \\
seeds & 0, 1, 2, 3, 4, 10, 11, 12, 13: one full-batch run per distinct seed, no exclusions \\
grokking rule & final test accuracy $\geq 0.9$, the final value being the mean over the last
 five checkpoints; all nine grok, final test $0.925$--$1.000$.
 $t_{\text{grok}}$ is the first checkpoint reaching half that value \\
recombination checkpoints & indices $0$, $\lfloor t_{\text{grok}}/2 \rfloor$,
 $t_{\text{grok}}$, $\lfloor (t_{\text{grok}} + T)/2 \rfloor$, $T$ \\
\bottomrule
\end{tabular}
\end{center}

The cell holds 27 run directories but only nine distinct seeds: the extra directories are
batch-size variants (batch 4 through 512) and re-runs of the same seed under a different
checkpoint-logging schedule, so pooling them would count pseudo-replicates and mix
hyperparameters. Taking one full-batch run per distinct seed gives the nine used here. The seed
identifiers are not contiguous because no seeds 5--9 were trained in this configuration.

The replication cells follow the same recipe except where stated: $S_4$ composition
($p = 24$, five runs, train fraction $0.8$, seeds 0--4), $\mathbb{Z}_{59}$ addition (nine runs,
train fractions $0.4$--$0.8$, seeds 0--4), and the modular-division Transformer of
Appendix~\ref{app:brown}.

\subsection{Populations: which runs support which claim}
\label{app:corpus}

The MLP training corpus holds \textbf{96} runs. Under the single grokking rule of
\S\ref{sec:setup}, \textbf{53} grok and the remaining \textbf{43} are non-generalising memorisers
(final train accuracy $\geq 0.95$, final test $< 0.9$). One run sits on the threshold: its last
checkpoint reaches $0.906$ test accuracy while the mean of its last five reaches $0.871$, and the
rule counts it as not grokked. The complete 116-network manifest, including the Transformer corpus
rows, is in the supplement. Each main claim rests on the population named here:

\begin{center}\small
\setlength{\tabcolsep}{5pt}
\begin{tabular}{@{}l p{0.35\textwidth} rr@{}}
\toprule
claim & population & runs & seeds \\
\midrule
intervention and recombination (\S\ref{sec:e1}--\S\ref{sec:shapley})
 & one full-batch run per distinct seed of the primary $\mathbb{Z}_{23}$ cell with the required
 checkpoints, all grokked (final test $0.925$--$1.000$) & 9 & 9 \\
$S_4$ replication (Appendix~\ref{app:crosscell}) & grokked runs of one configuration,
 train fraction $0.8$ & 5 & 5 \\
$\mathbb{Z}_{59}$ replication (Appendix~\ref{app:crosscell}) & grokked runs at three train
 fractions; see below & 9 & 5 \\
modular-division Transformer (Appendix~\ref{app:brown}) & confirmation seeds 100--109, every run
 reported; 8 pilot runs select the configuration and enter no reported interval & 10 & 10 \\
within-class change (supplement) & the MLP corpus plus three random-label controls & 99 & --- \\
\bottomrule
\end{tabular}
\end{center}

\paragraph{The $\mathbb{Z}_{59}$ population.} Two $\mathbb{Z}_{59}$ addition MLP populations are
distinguished throughout. The corpus census counts \textbf{12} runs at two distinct seeds spanning
train fractions $0.2$--$0.8$, of which 7 grok: the four low-train-fraction runs at $0.2$ and $0.3$
do not generalise, and two further runs use a different weight decay. The \emph{replication}
population is a different set of nine grokked runs at five distinct seeds and three train
fractions. Six of the nine are also corpus runs; the other three (seeds 2, 3 and 4 at train
fraction $0.8$) were trained for the replication, so the replication is not a subset of the
census.

\begin{center}\small
\begin{tabular}{lrrl}
\toprule
train fraction & runs & distinct seeds & seed identifiers \\
\midrule
$0.4$ & 2 & 2 & 0, 1 \\
$0.6$ & 2 & 2 & 0, 1 \\
$0.8$ & 5 & 5 & 0, 1, 2, 3, 4 \\
\midrule
\textbf{total} & \textbf{9} & \textbf{5 distinct} & \\
\bottomrule
\end{tabular}
\end{center}

Seeds 0 and 1 therefore contribute three runs each at different train fractions. The nine are not
nine independent seeds, and the replication is reported by train fraction throughout
(Appendix~\ref{app:crosscell}).
\src{RESULTS\_v6\_8/z59\_run\_audit.csv, z59\_population\_summary.csv}

MLPs: two hidden layers of width 200, no biases, one-hot inputs
$x = [\mathrm{onehot}(a),\allowbreak\ \mathrm{onehot}(b)]$. AdamW, lr $10^{-2}$, weight decay $0.03$,
$\varepsilon = 10^{-25}$, stablemax cross-entropy, full batch unless stated; 50{,}000 epochs for
most corpus MLPs and 76--401 checkpoints per run. $t_{\text{grok}}$ is the first checkpoint at
which test accuracy reaches 50\% of its final value, the final value being the mean over the last
five checkpoints; no smoothing is applied.

\subsection{Estimator definitions}
\label{app:estimators}

\begin{itemize}\itemsep2pt
\item \textbf{PH-dimension}~\citep{birdal2021intrinsic}:
  $E_\eta(X_n) = \sum_{e \in \mathrm{MST}(X_n)} |e|^\eta$; dimension $\eta/(1-s)$ with
  $s$ the slope of $\log E_\eta$ against $\log n$ over subsamples, $\eta = 1$. For a
  cloud of $N$ points the schedule is 11 subsample sizes starting at
  $\ell = \max(50, \lfloor h/5\rfloor)$, $h = \min(N, 1000)$, in steps of
  $\lfloor (h - \ell)/10 \rfloor$, so the largest size is $h$ rounded down to the step
  ($105$--$525$ on the 529-point complete grid): clouds with
  $N \geq 1000$ (the larger synthetic mixtures, native-size clouds) use the
  $[200, 1000]$ schedule of \citet{birdal2021intrinsic}, and the 400-point
  activation clouds use sizes 80--400. Five independent subsamples per size; edge-power
  sums averaged per size; one least-squares log--log fit; the subsample random stream is
  seeded identically for every cloud, so counterfactual clouds of equal size are compared
  on the same subsample indices. Not computable below $N = 50$.
\item \textbf{TwoNN}~\citep{facco2017estimating}: from $\mu = r_2/r_1$, fitted on the
  empirical CDF with the top decile discarded.
\item \textbf{MLE-ID}~\citep{levina2004maximum}: per-point
  \[ m_k(x) = \Big[\tfrac{1}{k-1}\textstyle\sum_{j<k}\log\big(T_k(x)/T_j(x)\big)\Big]^{-1}, \]
  at $k \in \{5,10,20\}$.
\item \textbf{GRIDE}~\citep{gride2022}: maximum-likelihood dimension from
  $\mu = r_{n_2}/r_{n_1}$ at $n_2 = 2n_1$; the estimator's \emph{order} is $n_1$ and its
  neighbourhood support is $n_2 = 2n_1$ points, which is the $q$ of the proposition in
  \S\ref{sec:why}. At $(n_1, n_2) = (1, 2)$ it reduces to TwoNN's likelihood.
\item \textbf{Effective rank}, the exponential of the spectral entropy of the normalised
  covariance eigenspectrum, is the one spectral statistic reported here. Correlation dimension,
  PCA participation ratio, spectral entropy and the $H_1$ persistence statistics appear only in
  the supplement's full battery, with their definitions.
\item \textbf{Persistent homology}~\citep{monod2026topological}: maximum and total $H_1$
  persistence of the Vietoris--Rips filtration on the centred, globally scaled cloud,
  distances normalised by the diameter.
\item \textbf{Clustering}: label-silhouette against true classes;
  NC1~\citep{papyan2020prevalence}; label-free \texttt{gap\_ratio} (median $k$-NN distance
  over median pairwise distance).
\end{itemize}

Throughout, ``calibrated at true dimension $d$'' is the operational criterion fixed before
any cell was classified: the estimator's median estimate on clouds of known dimension $d$ at
the measured $(K, m)$ lies within 25\% of $d$, with the correct ordering across adjacent
dimensions. ``Usable to'' in the calibration tables is the largest $d$ meeting this
criterion; ``ceiling'' is the largest value the estimator returns anywhere in the sweep.

\section{The centroid intervention: validation, calibration, and robustness}
\label{app:intervention}

The synthetic sweeps in this section vary separation at fixed true within-class dimension
($d = 5$ unless stated) and report each statistic's fold change. The complementary sweep, which
varies the true dimension at fixed clusteredness and asks whether each statistic still tracks it,
is in the supplement.

\subsection{Complete estimator battery for the intervention}
\label{app:e1full}

Every entry below is a median over the nine seeds at that $\alpha$ on the complete input grid,
and every fold is the ratio of the two medians named; the median of the per-seed folds agrees
with the $0 \to 8$ fold to $0.01$ for PH-dimension and TwoNN. Trace-matched and diameter-matched
normalisation give identical values because every statistic here is scale-invariant.

Beyond the two statistics carried through the paper (PH-dimension $15.5 \to 5.2 \to 1.5$ and
TwoNN $17.4 \to 14.8 \to 14.8$ at $\alpha = 0, 1, 8$), the two other calibrated estimators respond
in between: effective rank moves $23.3 \to 12.2 \to 9.3$ ($2.50\times$ over the sweep, seeds
$1.45$--$2.97$) and MLE-ID at $k = 10$ moves $15.3 \to 9.6 \to 9.6$ ($1.60\times$, seeds
$1.53$--$1.78$), the latter flat above $\alpha = 1$ as its fixed-order support predicts. The rest
of the battery is in the supplement. The complementary $\beta$ sweep multiplies every residual by one common factor, changing
within-class scale relative to centroid separation; after trace normalisation it is the $\alpha$
sweep at $\alpha = 1/\beta$. It gives PH-dimension $4.5\times$ against TwoNN $1.00\times$.
\src{RESULTS\_v6\_5/intervention\_battery\_summary.csv}

\subsection{Estimator calibration and positive controls}
\label{app:gate}
\label{app:calib}

On single unclustered clouds of known dimension, every dimension estimator tracks the truth
(rank $\rho = +0.98$), so the intervention results are not attributable to broken
estimators. Applying the calibration criterion of Appendix~\ref{app:estimators} on
unclustered clouds ($n = 400$, ambient 60, 5 seeds, $d \in \{2,\dots,10\}$):
\src{RESULTS/interv\_gate.csv, e8\_summary.csv}

Both estimators the paper carries pass: PH-dimension has rank $\rho = 0.990$, slope $0.877$, bias
$-0.101$ and MAE $0.284$ against known $d$, and TwoNN $\rho = 0.990$, slope $0.877$, bias
$-0.208$ and MAE $0.347$. They separate only under clustering, where PH-dimension moves
$5.94\times$ and TwoNN $1.44\times$ on clouds of unchanged true dimension, the failure mode this
paper is about. Effective rank ($1.68\times$) and MLE-ID at $k = 10$ ($1.58\times$) also pass;
the rest of the battery is in the supplement.

\subsection{Construction, sample size, and which inputs are measured}
\label{app:construction}\label{app:size}\label{app:b5}

Three audits of whether the intervention's response is a property of the construction rather
than of class arrangement. Every fold in this subsection uses the main text's convention: the
ratio of the seed medians at $\alpha = 0$ and $\alpha = 8$.

\begin{table}[htbp]
\centering\small
\caption{Intervention audits, primary experiment. Rows 1--2 vary how the synthetic clustered clouds are built; row 3
varies the point budget; rows 4--7 vary which inputs of the real primary networks are measured.
For seeds 10--13 the training-subsample and held-out rows use a re-drawn split (see text).
\src{RESULTS/robust\_c1\_armA.csv, robust\_c1\_armB.csv, robust\_size\_armA.csv,
b5\_splits.csv, RESULTS\_v6\_6/splits\_leakage\_summary.csv}}
\label{tab:audits}
\setlength{\tabcolsep}{4pt}
\begin{tabular}{@{}l p{0.36\textwidth} rr@{}}
\toprule
audit & what varies & PH-dim fold & TwoNN fold \\
\midrule
construction & within-class shape, centroid layout, cluster count, class balance
 & $3.3$--$6.9\times$ & $1.0$--$1.7\times$ \\
hostile geometry & anisotropic ellipsoids, per-class $d \in [2,8]$, five-fold density and size
 variation, nearly touching classes & $1.17$--$2.55\times$ & $1.00$--$1.09\times$ \\
sample size & $n = 100 \to 1600$ at $K = 8$, true $d = 5$ & $7.2 \to 4.8\times$
 & $1.8 \to 1.2\times$ \\
\midrule
inputs: complete grid & $n = 529$, $m = 23$ (the paper's population) & $10.4\times$
 & $1.18\times$ \\
inputs: training subsample & 400 training inputs, $m = 13$--$21$ & $11.5\times$ & $1.13\times$ \\
inputs: matched subsample & 400 inputs drawn from the whole grid, $m \approx 17$
 & $10.9\times$ & $1.17\times$ \\
inputs: held-out only & 106 held-out inputs, $m \approx 4.6$ & $11.9\times$
 & $\mathbf{1.86\times}$ \\
\bottomrule
\end{tabular}
\end{table}

The ordering of the two estimators is unchanged in every construction, including the
deliberately hostile within-class geometries, where conditional TwoNN is exactly $1.00\times$ as
its construction requires. The extreme small-$n$ rows of the sample-size sweep ($n \leq 48$,
where PH-dimension is not computable and persistence folds explode) describe clouds of three
points per cluster and correspond to no measurement in this paper.

The input-population rows show that the attribution is not an artefact of measuring the set the
network was fit on. At a matched 400-point budget the training subsample and a subsample of the
whole grid agree ($11.5\times$ against $10.9\times$ for PH-dimension, $1.13\times$ against
$1.17\times$ for TwoNN), and both differ from the complete grid only because they hold fewer
points per class. The held-out row is the informative one. There $L_2$ never reaches zero at any
$\alpha$: it falls to a median plateau of $0.038$ ($0.028$--$0.057$ across seeds) and stays there
in all nine seeds, whereas on the training and full-grid clouds it is zero in every seed from
$\alpha = 1.5$. The two-endpoint containment condition is therefore never satisfied on the
held-out sweep, and TwoNN keeps moving above $\alpha = 1$ there (per-seed changes up to $6\%$).
With only $m \approx 4.6$ points per class, containment is unattainable and the measured $L_2$ is
what removes the protection.

One correction applies to these rows. The analysis re-derived each run's train/held-out split from
its run seed, but seeds 10--13 were trained with a fixed split seed of 777
(Appendix~\ref{app:spec}). For those four seeds the ``training'' and ``held-out'' inputs are
therefore a random 423/106 partition of the grid rather than the split the network was fit on, and
the same holds for the 400-point training subsample used elsewhere as a matched-budget check. The
train/held-out contrast thus rests on seeds 0--4. The held-out row's loss of containment follows
from its $m \approx 4.6$ points per class, which any 106-point subset shares. The complete-grid
results in the main text use every input and do not depend on the split.

\section{The checkpoint recombination: definition, phases, and robustness}
\label{app:recomb}

\subsection{Recombination grid, factor orders, and Shapley shares}
\label{app:c1}\label{app:shapley}

For each of the 9 primary seeds, activations are taken at 5 checkpoints ---
initialisation, a pre-grokking checkpoint (halfway to $t_{\text{grok}}$ in checkpoint
index), $t_{\text{grok}}$, a post-grokking midpoint, and convergence --- and every $(s,t)$
pair is recombined as $\tilde{x}_i = \mu_{y_i,s} + (x_{i,t} - \mu_{y_i,t})$, then
trace-normalised exactly as in \S\ref{sec:e1}. The diagonal is the network's own
trajectory. The checkpoint-selection rule (indices $0$, $\lfloor t_{\text{grok}}/2
\rfloor$, $t_{\text{grok}}$, $\lfloor(t_{\text{grok}} + T)/2\rfloor$, $T$, in
checkpoint-index space) is hard-coded once in the grid-generation script, and every
analysis in this section reads the stored grid unchanged.

\paragraph{Input population.} The reported grid is measured on the complete
$\mathbb{Z}_{23} \times \mathbb{Z}_{23}$ input grid: $n = 529$ points, $K = 23$ classes, exactly
$m = 23$ points per class, held-out inputs included, in a fixed order that does not change across
checkpoints or counterfactual clouds. Since the estimator behaviour explained here depends on
points per class and the subject is generalisation, the complete grid is the primary population
and the earlier fixed 400-point training subsample (class sizes 13--21) is a matched-budget
robustness check. Paired per-seed differences between the two are small: the median PH-dimension
share moves by $-0.1$ percentage points (per-seed range $-7.0$ to $+6.4$) and TwoNN's by $-3.2$.
\src{RESULTS\_v6\_4/fullgrid\_recombine.csv, fullgrid\_vs\_400.csv}

Because the statistics are nonlinear, the two factor orders disagree: with $f(C, R)$ the
estimator on the recombined cloud,
\[
\varphi_{\mathrm{between}} = \tfrac12\big[f(C_0,R_0) - f(C_1,R_0)\big]
                            + \tfrac12\big[f(C_0,R_1) - f(C_1,R_1)\big],
\]
$\varphi_{\mathrm{within}}$ its mirror image, and
$\varphi_{\mathrm{between}} + \varphi_{\mathrm{within}} = f(C_0,R_0) - f(C_1,R_1)$: the two
shares sum to the observed diagonal change, averaging the two orders. The raw endpoint cells for
PH-dimension are the medians of Figure~\ref{fig:shap}a --- $f(C_0,R_0) = 23.5$,
$f(C_0,R_1) = 15.5$, $f(C_1,R_0) = 1.0$, $f(C_1,R_1) = 5.2$ --- and everything computed from them
per seed is in Table~\ref{tab:interaction}. Advancing centroids alone takes PH-dimension
essentially to its floor ($23.5 \to 1.0$), which is why the centroid-first attribution exceeds
100\%. The symmetric value is at least $84\%$ in every seed, while under the centroid-second
order three of the nine fall just below half, at $46\%$, $49\%$ and $49\%$, so a majority under
both orders in every seed is not claimed; what holds in every seed is the symmetric allocation
and the ordering of the raw contributions ($16.5$ against $1.8$ estimator units).

\begin{table}[htbp]
\centering\small
\caption{Symmetric centroid shares of the initialisation-to-convergence change on the complete
input grid, median over the 9 primary seeds. The fourth column is the seed minimum and maximum.
The fifth is a 95\% percentile bootstrap interval for the median from 10{,}000 resamples in which
the nine training seeds are the resampling unit; it is secondary to the raw seed variation.
Shares for the remaining statistics of the battery are in the supplement.
\src{RESULTS\_v6\_4/fullgrid\_summary.csv}}
\begin{tabular}{lrrll}
\toprule
statistic & centroid & residual & seed min--max & seed bootstrap \\
\midrule
PH-dimension & $\mathbf{90\%}$ & $10\%$ & $84$--$91\%$ & $86$--$91\%$ \\
effective rank & $65\%$ & $35\%$ & $55$--$67\%$ & $61$--$67\%$ \\
MLE-ID $k{=}10$ & $32\%$ & $68\%$ & $29$--$34\%$ & $29$--$33\%$ \\
\textbf{TwoNN} & $\mathbf{-2\%}$ & $102\%$ & $-9$--$13\%$ & $-6$--$6\%$ \\
\bottomrule
\end{tabular}
\end{table}

The label-silhouette row of the underlying grid serves as a construction check: the
clustering change itself is carried predominantly by the centroid factor in these runs,
consistent with the observed growth of class separation.
Uncertainty sources are quantified separately rather than pooled: training-seed variability
(the seed ranges and bootstrap intervals above), PH-dimension re-evaluation noise (coefficient
of variation $0.37\%$ over repeated subsample draws), input population (the paired full-grid
against 400-point comparison above), fixed Euclidean preprocessing
(Appendix~\ref{app:preproc}), and the factor-order interaction (Table~\ref{tab:interaction}).

\subsection{Interaction, and the four-segment allocation}
\label{app:ckpt}

Every quantity here is computed per seed from that seed's own four cells and only then
summarised. Medians of per-seed calculations are not the same object as calculations on the
displayed median table; for PH-dimension the two agree to $0.01$ on $\Delta$ and $I$ and to
$0.15$ on $\varphi_{\mathrm{centroid}}$, but the distinction is kept throughout.

\begin{table}[htbp]
\centering\small
\caption{Endpoint decomposition per seed, primary experiment, complete input grid, nine seeds.
Raw units are estimator units; shares are of that seed's own diagonal change. $I$ is the signed
interaction $f_{00} - f_{10} - f_{01} + f_{11}$. Ranges are the seed minimum and maximum, not
confidence intervals. \src{RESULTS\_v6\_8/endpoint\_interaction.csv}}
\label{tab:interaction}
\setlength{\tabcolsep}{5pt}
\begin{tabular}{lrrrr}
\toprule
& \multicolumn{2}{c}{PH-dimension} & \multicolumn{2}{c}{TwoNN} \\
\cmidrule(lr){2-3}\cmidrule(lr){4-5}
quantity & median & seed range & median & seed range \\
\midrule
diagonal change $\Delta$ & $18.29$ & $[17.58, 19.99]$ & $12.19$ & $[10.50, 14.05]$ \\
centroids advanced first & $22.47$ & $[21.54, 24.51]$ & $-1.81$ & $[-5.16, 2.77]$ \\
centroids advanced second & $10.21$ & $[8.68, 10.76]$ & $2.62$ & $[0.33, 3.87]$ \\
interaction $I$ & $12.14$ & $[11.13, 15.08]$ & $-4.44$ & $[-9.02, 2.23]$ \\
$I / \Delta$ & $0.66$ & $[0.61, 0.75]$ & $-0.36$ & $[-0.84, 0.17]$ \\
$\varphi_{\mathrm{centroid}}$ & $16.53$ & $[15.11, 17.16]$ & $-0.17$ & $[-1.14, 1.65]$ \\
$\varphi_{\mathrm{residual}}$ & $1.83$ & $[1.59, 3.24]$ & $11.44$ & $[10.66, 13.53]$ \\
\midrule
centroid share, first order & $123\%$ & $[121, 124]$ & $-17\%$ & $[-48, 21]$ \\
centroid share, second order & $58\%$ & $[46, 59]$ & $21\%$ & $[3, 36]$ \\
\textbf{symmetric share} & $\mathbf{90\%}$ & $[84, 91]$ & $\mathbf{-2\%}$ & $[-9, 13]$ \\
\bottomrule
\end{tabular}
\end{table}

\paragraph{Separation scale at the endpoints.}\label{app:scaleratio} Write $a$ for the
root-mean-square norm of the centred centroid part $\mu_{y_i} - \mu$ and $b$ for that of the
residual part $x_i - \mu_{y_i}$. Their ratio $a/b$ is $0.116$ at initialisation (seeds
$0.114$--$0.118$) and $2.58$ at convergence (seeds $2.27$--$3.11$). These values are computed post
hoc from stored endpoint activations of the eight primary seeds whose recombination cells those
activations reproduce to within $0.1\%$; the stored activations for the ninth seed come from a different
run of that seed and are excluded. Trace normalisation removes one global scale per cloud but not
this ratio, so the centroid factor in Equation~\ref{eq:recomb} moves both the arrangement and
the separation of the classes. At matched separation, centroid arrangement leaves PH-dimension
nearly unchanged (Appendix~\ref{app:dissoc}), so on these clouds PH-dimension's centroid
contribution reflects separation more than arrangement.

\paragraph{Four-segment checkpoint-partition allocation.} The recombination grid holds five
checkpoints per seed,
so the same two-factor decomposition can be evaluated on each consecutive segment
$(t_j, t_{j+1})$ and the four segment allocations summed. $t_{\text{grok}}$ enters only as an
operational checkpoint that subdivides the trajectory; it is not a privileged definition of the
transition. The segment diagonals telescope to the endpoint diagonal --- the two agree to
$7 \times 10^{-15}$ per seed --- so the endpoint and four-segment allocations divide exactly the same
measured change. They divide it differently.

\begin{table}[htbp]
\centering\small
\caption{Segment allocations and their sum, PH-dimension, primary experiment, raw estimator
units, medians over nine seeds. Checkpoint indices: 0 initialisation, 1 pre-grok, 2
$t_{\text{grok}}$, 3 post-grok midpoint, 4 convergence. The diagonal seed range is
$[17.58, 19.99]$ for both totals and the four-segment centroid sum ranges $[31.60, 34.71]$
against
$[15.11, 17.16]$ at the endpoints. The four segments are a finite partition of counterfactual
cells, not the optimisation path, and are not independent samples.
\src{RESULTS\_v6\_8/checkpoint\_path.csv, checkpoint\_path\_summary.csv}}
\label{tab:path}
\setlength{\tabcolsep}{5pt}
\begin{tabular}{lrrrr}
\toprule
segment & $\Delta$ & $\varphi_{\mathrm{centroid}}$ & $\varphi_{\mathrm{residual}}$ & $I$ \\
\midrule
$0 \to 1$ (init $\to$ pre-grok) & $11.77$ & $13.42$ & $-1.48$ & $17.78$ \\
$1 \to 2$ (pre-grok $\to t_{\text{grok}}$) & $1.71$ & $2.73$ & $-1.02$ & $0.09$ \\
$2 \to 3$ ($t_{\text{grok}} \to$ post-mid) & $3.24$ & $8.92$ & $-5.68$ & $-0.72$ \\
$3 \to 4$ (post-mid $\to$ conv.) & $1.30$ & $8.21$ & $-6.63$ & $-5.35$ \\
\midrule
sum of segments & $18.29$ & $33.18$ & $-14.89$ & \\
direct endpoint & $18.29$ & $16.53$ & $1.83$ & $12.14$ \\
\midrule
\multicolumn{5}{@{}l}{centroid share: four-segment sum $180\%$ $[171, 187]$, direct endpoint
 $90\%$ $[84, 91]$} \\
\bottomrule
\end{tabular}
\end{table}

The four-segment sum assigns roughly twice as much to the centroid factor as the endpoint
decomposition
does, because each segment's own interaction is split within that segment rather than once
across the whole interval. For TwoNN the four-segment centroid share is $28\%$ $[11, 38]$ against $-2\%$
$[-9, 13]$ at the endpoints. What survives both partitions, in every seed, is the ordering: the
centroid contribution exceeds the residual contribution for PH-dimension and does not for TwoNN.
The percentage is a property of the partition as well as of the representation.

\subsection{The same decomposition at the first hidden layer}
\label{app:layers}

The claim concerns one late representation. Repeating the endpoint decomposition at the first
hidden layer, on the same nine seeds, the same complete input grid, the same metric and the same
protocol, bounds it. Activations are regenerated by forward passes through the existing
checkpoints.

\begin{center}\small
\setlength{\tabcolsep}{4pt}
\begin{tabular}{llrrrrl}
\toprule
layer & estimator & silhouette & $L_2$ & value & $I$ & symmetric share \\
 & & init $\to$ conv & init $\to$ conv & init $\to$ conv & & (seed range) \\
\midrule
first hidden & PH-dim & $-0.030 \to +0.011$ & $1.00 \to 1.00$ & $34.8 \to 51.5$ & $42.8$
 & $-63\%$ $[-159, 349]$ \\
 & TwoNN & & & $36.6 \to 51.6$ & $0.5$ & $37\%$ $[-242, 56]$ \\
\midrule
pre-logit & PH-dim & $-0.036 \to +0.554$ & $1.00 \to 0.00$ & $23.5 \to 5.2$ & $12.1$
 & $\mathbf{90\%}$ $[84, 91]$ \\
 & TwoNN & & & $26.5 \to 14.8$ & $-4.4$ & $\mathbf{-2\%}$ $[-9, 13]$ \\
\bottomrule
\end{tabular}
\end{center}

The first hidden layer never enters the clustered regime: its label silhouette stays within
$0.05$ of zero and $L_2 = 1.00$ at both endpoints in every seed, so no point has both of its two
nearest neighbours within its own class at either end. Both statistics \emph{rise} there rather
than falling. The decomposition is correspondingly unstable across seeds: for PH-dimension the
interaction ($42.8$) exceeds the diagonal change (median $13.1$) in magnitude, and for both
statistics the symmetric share ranges over hundreds of percent across seeds. The attribution
reported in this paper is a property of the late, class-clustered representation, and does not
transfer to a layer where the selected class partition has little geometric expression. That the
partition has little geometric expression here does not mean the layer carries no class-relevant
information; it means label-conditioned attribution is unstable there.
\src{RESULTS\_v6\_8/layer\_audit.csv, layer\_audit\_summary.csv}

\subsection{Across cells}
\label{app:crosscell}

The same endpoint protocol on every grokked run of three further cells. Shares are not computed
where a run's own training-time change is below 5\% of its initial value, since the quotient is
then dominated by noise. The three cells are not equivalent replication populations. $S_4$ is
five grokked runs of one configuration; the $\mathbb{Z}_{59}$ set spans three train fractions
with two, two and five runs and only five distinct seeds (Appendix~\ref{app:corpus}); the
Transformer cell is a separate experiment (Appendix~\ref{app:brown}).

\begin{table}[htbp]
\centering\small
\caption{Centroid share of the initialisation-to-convergence change, per cell and, for
$\mathbb{Z}_{59}$, per train fraction. MLP rows use each run's fixed 400-point input subsample
(Appendix~\ref{app:crossleak}); the Transformer row uses the complete validation cloud, with
PH-dimension fitted on the subsample schedule of Appendix~\ref{app:brown}. Bracketed intervals are minima and maxima over the runs in
that group; the two-run groups give both raw values instead, since a median and range over two
runs is not a population estimate. The $\mathbb{Z}_{59}$ pooled row is a descriptive summary of a
heterogeneous set and is marked as such. The endpoint interaction is reported in full for the
primary experiment in Table~\ref{tab:interaction}. \src{RESULTS/v3\_crosscell.csv,
RESULTS\_v6\_8/z59\_by\_train\_fraction.csv}}
\label{tab:crosscell}
\setlength{\tabcolsep}{4pt}
\begin{tabular}{llrrrr}
\toprule
cell & group & runs & seeds & PH-dim & TwoNN \\
\midrule
$S_4$ MLP & tf $0.8$ & 5 & 5 & $89\%$ & $-13\%$ \\
\midrule
$\mathbb{Z}_{59}$ MLP & tf $0.4$ & 2 & 2 & $111\%$, $101\%$ & $45\%$, $28\%$ \\
 & tf $0.6$ & 2 & 2 & $104\%$, $102\%$ & $30\%$, $36\%$ \\
 & tf $0.8$ & 5 & 5 & $105\%$ $[97, 111]$ & $36\%$ $[32, 44]$ \\
 & \emph{pooled, heterogeneous} & \emph{9} & \emph{5} & \emph{$104\%$ $[97, 111]$}
 & \emph{$36\%$ $[28, 45]$} \\
\midrule
Transformer (div 97) & confirm & 9 & 9 & $124\%$ $[109, 156]$ & $21\%$ $[3, 39]$ \\
\bottomrule
\end{tabular}
\end{table}

The three train fractions agree, so pooling hides no disagreement, but nine runs at five distinct
seeds are not nine independent confirmations. The local estimators' shares rise on
$\mathbb{Z}_{59}$; Appendix~\ref{app:crossleak} measures the leakage that removes their
protection there.

A small Transformer cell from the corpus ($\mathbb{Z}_{23}$ addition, three runs) is not reported
as a cell. Two of its runs grok, and in both PH-dimension rises slightly over training, from
initial values near $3.7$ (diagonal changes $-0.01$ and $-0.34$). The first is below the 5\%
denominator condition, which leaves a single decomposable run, too few to summarise. The third
run reaches final test accuracy $0.89$ and does not grok under the rule of \S\ref{sec:setup}.

\subsection{Measured leakage on the replication cells}
\label{app:crossleak}

Small classes make cross-class leakage more likely, but the invariance of
Appendix~\ref{app:proof} is conditioned on $L_q$, not on $m$, so $L_2$ is measured directly on
the clouds the shares above are computed from. The four endpoint recombination cells are rebuilt
under the identical protocol --- same 400-point subsample, same fixed random stream, same trace
normalisation --- and $L_2$ is evaluated on each. The primary $\mathbb{Z}_{23}$ cell is measured
the same way as a reference row. \src{RESULTS\_v6\_6/crosscell\_leakage.csv,
crosscell\_leakage\_summary.csv}

\begin{table}[htbp]
\centering\small
\caption{$L_2$ on the endpoint recombination clouds, grokked runs, fixed 400-point input
subsample, unaligned frames. $C_0$/$C_1$
are initial/converged centroids and $R_0$/$R_1$ initial/converged residuals, so $f(C_0,R_0)$ and
$f(C_1,R_1)$ are the network's own endpoint states. The centroid factor is the step
$C_0 \to C_1$ at a fixed residual state; the invariance needs $L_2 = 0$ at both of its clouds.
The last column is the TwoNN centroid share from the table above.}
\label{tab:crossleak}
\setlength{\tabcolsep}{4pt}
\begin{tabular}{lrrrrr}
\toprule
cell (grokked runs) & $m$ & $L_2$ at $f(C_0,\cdot)$ & $L_2$ at $f(C_1,R_1)$
 & runs with $L_2 = 0$ & TwoNN \\
 & & median & median [min, max] & at $f(C_1,R_1)$ & share \\
\midrule
$\mathbb{Z}_{23}$ primary (9) & $17.4$ & $1.000$ & $0.000$ $[0.000, 0.010]$ & 6 / 9 & $-2\%$ \\
$S_4$ (5)                     & $16.7$ & $1.000$ & $0.000$ $[0.000, 0.000]$ & \textbf{5 / 5} & $-13\%$ \\
$\mathbb{Z}_{59}$ (9)         & $6.8$  & $1.000$ & $0.005$ $[0.000, 0.028]$ & \textbf{1 / 9} & $+36\%$ \\
\bottomrule
\end{tabular}
\end{table}

At the initial end every cell has $L_2 = 1.00$: before the classes separate, no point has both
of its two nearest neighbours within its own class. The two-endpoint condition therefore fails at the
initial end in every cell, including the primary one, so the lemma never licenses TwoNN over an
initialisation-to-convergence recombination anywhere in this paper. TwoNN's small share on
$\mathbb{Z}_{23}$ and $S_4$ is an empirical result, not a guaranteed one.

The cells do differ at the converged end, and the TwoNN shares order with that difference rather
than with $m$ alone. $L_2$ is exactly zero in every $S_4$ run and in six of nine primary runs,
where TwoNN's share is negative, and non-zero in eight of nine $\mathbb{Z}_{59}$ runs, where it
rises to $36\%$. The $\mathbb{Z}_{59}$ cell is also the one whose measurement budget leaves
${\sim}7$ points per class rather than ${\sim}17$. Small $m$ makes leakage more likely and the
measured $L_2$ is what the invariance argument is conditioned on, but with nine and five runs and
one $m$ per cell these three rows cannot separate the two variables. We do not claim they do.

\subsection{The modular-division Transformer experiment}
\label{app:brown}

This cell tests both sides of the paper's contrast in the setting closest to a published
measurement: the modular-division grokking experiment of \citet{brown2022intrinsic}, who report
a TwoNN drop in last-layer activations at the transition. Full per-seed leakage columns, the
second weight-decay configuration, and the training and analysis command lines are in the
supplement.
\src{RESULTS/brown\_transformer\_*.csv}

\paragraph{Specification and deviations.} Following their Appendix~A and the implementation they
cite for the dataset~\citep{snell2022grokking}: modular division mod $97$
($c = a b^{p-2} \bmod p$, $a \in \{0..96\}$, $b \in \{1..96\}$, 9312 pairs), the sequence
$[a, \circ, b, =]$ read at the last position; a two-layer, four-head, 128-dimensional Transformer
decoder from the HuggingFace library; Adam with $\beta = (0.9, 0.98)$, constant learning rate
$10^{-3}$, 40{,}000 steps.

The analysed tensor is the output of the second and final transformer block, captured by a
forward hook on that block: the residual stream after the block's MLP residual addition, before
the final LayerNorm, read at the last (answer) token position. On the complete validation set this
is a $7916 \times 128$ matrix. It is the complete block output, not the MLP sublayer output taken
before the residual addition. \citet{brown2022intrinsic} describe ``last-layer activations''
without stating whether their tensor is taken before or after the final LayerNorm, so exact
representational equivalence is not established and this cell is a documented close
reimplementation rather than a rerun of their code. Further deviations, all recorded in the
experiment README: batches of 512 train pairs sampled with replacement (batch size is not stated
in the paper); train and validation accuracy evaluated on the complete splits rather than sampled
batches; splits, batching, and initialisation seeded per run; PyTorch rather than the original
framework version. The validation cloud is used whole for the neighbour statistics: $n = 7916$
points, $m \approx 82$ per class, so no subsampling places the experiment in the small-$m$
regime. PH-dimension is different. Its fit uses subsamples, and on a cloud this large the
schedule caps at 1000 points --- eleven sizes from 200 to 1000, the schedule of
\citet{birdal2021intrinsic} --- so every PH-dimension value quoted for this cell is a
finite-sample estimate from at most 1000 of the 7916 points. The same frozen schedule and the
same seeded subsample stream are used for every real and counterfactual cloud in the comparison,
so the four recombination cells are fitted on identical subsample indices.

\paragraph{Is this a replication under their estimator?} \citet{brown2022intrinsic} specify TwoNN
with $\mu = r^{(2)}/r^{(1)}$ and a least-squares line through the origin, as we do; the trimming
differs, since this paper discards the top decile of $\mu$ and they state no discard. A literal
no-discard fit is undefined because the largest $\mu$ gives $-\log(1 - F) = \infty$ under
$F = i/N$, so both defensible readings of their convention were implemented: one keeps $F = i/N$
and drops only that single final point, the least trimming that leaves the fit defined, and the
other uses the plotting position $F = i/(N+1)$ and keeps every point. Both were run on
all 97 saved checkpoints of all ten confirmation seeds and pushed through the same plateau rule
and $2\times2$ attribution. The plateau-to-convergence decline is $5.63$ estimator units under
our rule (seeds $2.9$--$9.1$), $5.11$ and $5.08$ under the two readings of theirs, with
within-class shares of $115\%$, $116\%$ and $117\%$ and the decline assigned to the residual
factor in every seed under all three. The choice of convention does not matter.
\src{RESULTS\_v6\_4/brown\_exact\_attribution.csv}

\paragraph{Configuration selection.} The published grid crosses four training fractions with four
weight decays. Before any run, the two published curves showing the clearest delayed
generalisation were selected as pilots, $(p, \mathrm{WD}) = (0.15, 10^{-2})$ and
$(0.15, 10^{-3})$, and a pre-stated deterministic rule --- most pilot seeds reaching $0.90$, then
higher median final accuracy --- selected $(0.15, 10^{-3})$ before any decomposition was computed.
Pilot runs enter no confirmatory interval. The unselected setting, which has stored checkpoints
for two seeds, gives the same qualitative boundary but two seeds support no confirmatory claim.

\paragraph{Outcome, all ten confirmation seeds.} Seeds 100--109, 40{,}000 steps each, every run
retained: nine grokked ($t_{\text{grok}}$ 10.8k--25.5k steps, final validation accuracy
$\geq 0.999$) and one (seed 102) did not leave the memorisation plateau (final validation
accuracy $0.013$). All ten have an appreciable PH-dimension change by the 5\% criterion.

\begin{table}[htbp]
\centering\small
\caption{Per-seed outcome over initialisation to convergence, modular-division Transformer, all ten
confirmation seeds, complete validation set. The
non-grokking seed 102 is reported and excluded from the medians quoted for the grokked seeds.
Full per-seed values, including the leakage columns, are in the verified CSV.
\src{RESULTS/brown\_transformer\_attribution\_summary.csv}}
\setlength{\tabcolsep}{5pt}
\begin{tabular}{lrrrr}
\toprule
group & seeds & PH-dim init $\to$ conv & PH share & TwoNN share \\
\midrule
grokked & 9 & $10.2$--$12.9 \to 2.3$--$3.8$ & $124\%$ $[109, 156]$ & $21\%$ $[3, 39]$ \\
\emph{not grokked (102)} & \emph{1} & \emph{$11.8 \to 17.7$} & \emph{$-43\%$} & \emph{$20\%$} \\
\bottomrule
\end{tabular}
\end{table}

\paragraph{Brown's temporal result reproduces.} TwoNN does not fall monotonically from
initialisation here. At initialisation the cloud is degenerate for a fixed-order estimator,
because $a \div b$ and $b \div a$ receive near-identical activations before the attention pattern
differentiates the argument positions, giving $L_2 = 0.99$ and a depressed estimate. TwoNN then
rises through memorisation to a plateau (median $19.1$) and falls at the transition by 25--50\% of
it (median 33\%) in every grokked seed, while the non-grokked seed stays at its plateau. This is
the decline \citet{brown2022intrinsic} report.

\paragraph{The two intervals.} Over initialisation to convergence --- the interval used for the
primary experiment and both MLP replications --- the centroid share of PH-dimension's change is
$124\%$ across the nine grokked seeds, seed range $[109, 156]$, with order-specific medians
$103\%$ $[100, 108]$ and $149\%$ $[115, 207]$: in this modular-division Transformer cell a
centroid majority holds in every seed under both orders, which it does \emph{not} do in the
primary MLP experiment on the complete input grid. Shares above $100\%$ arise because advancing the
residuals alone raises PH-dimension while centroid motion alone accounts for the entire fall.
Procrustes alignment changes this share by $0.2$ points. Brown's phenomenon is the TwoNN decline
after memorisation, so the matched decomposition uses that interval instead. The plateau
checkpoint is fixed by an outcome-only rule recorded before the decomposition was run: the last
saved checkpoint before $t_{\text{grok}}$ with validation accuracy at most $0.10$ and training
accuracy at least $0.99$. No representation statistic enters the rule. It selects checkpoints
between steps 8500 and 20{,}000 across seeds, at which $L_2 = 0.98$ in the median; at convergence
$L_2 = 0$.

\begin{table}[htbp]
\centering\small
\caption{Plateau-to-convergence decomposition, modular-division Transformer, nine grokked seeds,
complete validation set, unaligned frames. Positive raw
change means the statistic falls. Shares are of that seed's own raw change, reported as
$1 - \text{centroid}$, so a value near $100\%$ means the decline is carried by the within-class
factor. \src{RESULTS/brown\_transformer\_plateau.csv}}
\begin{tabular}{llrrrr}
\toprule
& \multicolumn{2}{c}{raw change (units)} & \multicolumn{3}{c}{within-class share} \\
\cmidrule(lr){2-3}\cmidrule(lr){4-6}
statistic & median & seed range & centroids first & centroids second & symmetric \\
\midrule
TwoNN & $+5.63$ & $[+2.94, +9.06]$ & $131\%$ $[98, 261]$ & $100\%$ $[97, 100]$ & $115\%$ $[99, 179]$ \\
PH-dimension & $+14.61$ & $[+12.94, +15.28]$ & $99\%$ $[54, 125]$ & $82\%$ $[73, 89]$ & $92\%$ $[64, 107]$ \\
\bottomrule
\end{tabular}
\end{table}

Both factor orders attribute the TwoNN decline to the residual factor, in every seed. With
centroids advanced second the centroid contribution is at most $0.09$ units against a median
decline of $5.63$, and is below $0.01$ in seven of nine seeds. That near-invariance is
\emph{empirical}, not licensed by the lemma. The centroids-second move holds residuals at
convergence and advances the centroids, so its two clouds are $f(C_{\text{plateau}},
R_{\text{conv}})$ and $f(C_{\text{conv}}, R_{\text{conv}})$, and the lemma needs $L_2 = 0$ in
both. Measured on the hybrids rather than on the real endpoints, $L_2 = 0$ at
$f(C_{\text{conv}}, R_{\text{conv}})$ in all nine grokked seeds but the hybrid
$f(C_{\text{plateau}}, R_{\text{conv}})$ is class-contained in only four; the other five carry
$L_2$ between $0.00013$ and $0.0269$. The containment condition therefore holds in four of nine
seeds, and the small centroid contribution in the remaining five is measured rather than
guaranteed. With centroids advanced first the contribution is negative in seven of nine seeds,
meaning that centroid repositioning alone raises TwoNN rather than lowering it. Procrustes
alignment changes the symmetric share by $1.0$ point.
\src{RESULTS\_v6\_8/brown\_hybrid\_leakage.csv}

PH-dimension's decline over the same later interval is also predominantly within-class
(symmetric within-class share $92\%$, seed range $[64, 107]$), so the two intervals disagree for
PH-dimension in this cell. The trajectory shows the shape of the disagreement
(Figure~\ref{fig:brown}): PH-dimension is non-monotonic here, rising from about $11$ at
initialisation to about $17$ at the plateau before falling to about $2.5$. In this cell the
PH-dimension change is consistent with a shift in the balance between cross-class connector
energy and within-class MST energy. The recombination identifies which factor carries the
measured change on each interval. In the
primary MLP experiment PH-dimension falls monotonically and centroid dominance holds over every
sub-interval carrying an appreciable change (Appendix~\ref{app:ckpt}). The interval dependence is
a property of this Transformer cell, and any attribution quoted for it must name its interval.

\paragraph{The intervention on these clouds.} Applying the centroid intervention of
\S\ref{sec:e1} to each converged cloud, over $\alpha \in [1, 8]$ TwoNN is constant at $13.07$ to
four decimal places while PH-dimension falls a further factor of $2.2$: both the invariance and
the spanning-statistic response reproduce here.

\subsection{Frame, exactness, and a second fixed metric}
\label{app:align}\label{app:exact}\label{app:preproc}

Three checks on whether the decomposition is an artefact of the coordinates it is computed in.

\paragraph{Coordinate frame.} Mixing centroids from checkpoint $s$ with residuals from
checkpoint $t$ presumes a shared frame, and hidden representations are free to rotate during
training. Aligning every checkpoint to the converged frame by orthogonal Procrustes before
recombining is a genuine stress test --- at initialisation the Procrustes fit to the converged
frame has $R^2 = 0.000$ and CKA $0.066$ --- and on that population every one-factor share and
every Shapley share moves by less than $2.3$ percentage points, with the mixed clouds differing by under
$0.1\%$ in TwoNN. This check was run on the earlier fixed 400-point training subsample, where the
centroid-first share is $116\%$ and the symmetric share $89\%$ aligned and unaligned alike; the
main text's $123\%$ and $90\%$ are the same quantities on the complete 529-point input grid, and
the alignment check was not repeated there, so its bound is established on the 400-point
population only. The insensitivity has a
structural reason: a common rotation
of the residual block leaves every within-class distance exactly invariant and enters cross-class
distances only through the cross term of
$\|\Delta_{ij}\|^2 = \|\Delta^{\text{cen}}\|^2 + \|\Delta^{\text{res}}\|^2 +
2\langle \Delta^{\text{cen}}, \Delta^{\text{res}}\rangle$, which is small once the centroids are
separated. \src{RESULTS/v2\_align\_*.csv}

\paragraph{Numerical exactness.} Equation~\ref{eq:interv} preserves every same-class distance
exactly; each measured cloud is then divided by one cloud-specific global scale, after which
those distances are preserved only up to a single common factor. Both statements are checked on
all 9 primary seeds, over the whole $\alpha$ sweep, on the complete input grid.

The figures below are observed numerical discrepancies, measured on all 9 seeds over the whole
$\alpha$ sweep on the complete input grid. Same-class distances before global scaling agree to a relative
$2.7 \times 10^{-7}$ (they are computed on raw activations, whose distances are of order $10^4$,
so the relative figure is the meaningful one), and the spread of the common scale factor within a
cloud is $7.4 \times 10^{-7}$. TwoNN distance ratios agree to $7.3 \times 10^{-7}$ on the points
whose $q$-nearest neighbourhoods are class-contained at \emph{both} endpoints, which is the
condition the lemma of \S\ref{sec:why} requires. The diagonal recombination cells reproduce the
real checkpoint statistic to $1.5 \times 10^{-7}$ for PH-dimension and $3.8 \times 10^{-7}$ for
TwoNN, so a diagonal cell is the recorded value and not a reconstruction of it.
\src{RESULTS\_v6\_4/exactness\_summary.csv}

\paragraph{A second fixed Euclidean metric.} One diagonal standardisation is estimated per seed
from the pooled real endpoint clouds, frozen, and applied identically to every counterfactual
cloud and every point of the sweep; estimating it per cloud would change the intervention itself.
Features whose pooled standard deviation is below $10^{-8}$ of the largest are dropped (193--200
of 200 kept). This tests a second fixed Euclidean metric, not metric-free invariance; row-wise
cosine normalisation is excluded deliberately, being nonlinear in a way that would change
within-class distances as centroids move.

Under this metric PH-dimension is not estimable at \emph{initialisation}: its own log--log fit
quality collapses there and nowhere else (minimum $R^2$ over the 9 seeds $\mathbf{0.478}$ at
initialisation against $\geq 0.998$ at the four later checkpoints, where the raw pipeline gives
$1.000$ throughout), the returned value scatters between $2.3$ and $24.0$, and 3 of 36 endpoint
cells return nothing. The endpoint decomposition therefore cannot be computed under this
preprocessing. Decomposed instead over pre-grokking to convergence, where both metrics are inside
the estimator's validated regime, the centroid share is $161\%$ (seeds $142$--$176\%$) raw
against $188\%$ ($161$--$281\%$) standardised. On \emph{this} interval, and not on the
initialisation-to-convergence interval where the claim is not claimed, a majority holds under
both orders in every seed in both pipelines. The qualitative attribution survives the change of
metric; the percentage does not. So
the initialisation-to-convergence result is a statement about the raw activation geometry.
\src{RESULTS\_v6\_4/fullgrid\_recombine.csv, fullgrid\_summary.csv}

\section{Why estimator scale matters: proof, mixture model, and synthetic validation}
\label{app:scalepart}

\subsection{Proof of the fixed-order proposition}
\label{app:proof}

\paragraph{Setting.} Points $x_1, \dots, x_n \in \mathbb{R}^D$ with class labels
$y_i \in \{1, \dots, K\}$ and class means $\mu_k$. A \emph{classwise similarity
transformation} is any map
\[
T(x_i) \;=\; c_{y_i} + \lambda\,(x_i - \mu_{y_i}),
\qquad c_1, \dots, c_K \in \mathbb{R}^D \text{ arbitrary},\quad \lambda > 0,
\]
optionally composed with a global similarity of $\mathbb{R}^D$: each class is repositioned
rigidly while every within-class offset is rescaled by one common factor. The intervention
of \S\ref{sec:e1} is the case $c_k = \mu + \alpha(\mu_k - \mu)$, $\lambda = 1$; the trace
normalisation applied before measurement contributes only the permitted global similarity.
For $q \in \mathbb{N}$ write $N_q(i)$ for the set of the $q$ nearest neighbours of $x_i$
(ties broken by index), and $L_q$ for the fraction of points $i$ with
$N_q(i) \not\subseteq \{j : y_j = y_i\}$.

\paragraph{Proposition.} Suppose $L_q = 0$ both before and after $T$. Then for every $i$:
(a) the neighbour set is preserved, $N_q^{T}(i) = N_q(i)$; (b) every pairwise distance among
$\{x_i\} \cup N_q(i)$ is multiplied by the same factor $\lambda$; hence (c) any statistic
that depends on the configuration only through ratios of distances among each point and its
$q$ nearest neighbours is invariant under $T$. TwoNN is the case $q = 2$; MLE-ID at
neighbourhood size $k$ is $q = k$; GRIDE at order $n_1$ uses neighbours up to $n_2 = 2n_1$
and is the case $q = n_2$.

\paragraph{Proof.} For same-class points $y_i = y_j$,
\[
\|T(x_i) - T(x_j)\| \;=\; \|\lambda (x_i - \mu_{y_i}) - \lambda (x_j - \mu_{y_j})\|
\;=\; \lambda \|x_i - x_j\|,
\]
since $c_{y_i} = c_{y_j}$ and $\mu_{y_i} = \mu_{y_j}$ cancel. So all within-class distances
scale by the common $\lambda$, which proves (b) once (a) is established. For (a): by
hypothesis $N_q(i)$ lies in class $y_i$, and it consists of the $q$ same-class points
nearest to $x_i$. After $T$, the hypothesis $L_q^{T} = 0$ says $N_q^{T}(i)$ again lies in
class $y_i$, so $N_q^{T}(i)$ consists of the $q$ same-class points nearest to $T(x_i)$. But
the same-class distances are a common positive multiple of the originals, so the distance
ordering of same-class points about $x_i$ is unchanged, and the $q$ nearest same-class
points are the same points: $N_q^{T}(i) = N_q(i)$. (c) is immediate from (a) and (b): every
distance entering the statistic is multiplied by $\lambda$, so every ratio is unchanged, and
a global similarity multiplies all distances by a further common factor, which likewise
cancels in ratios. \hfill$\square$

\paragraph{Both hypotheses are needed.} Dropping the ``after'' hypothesis breaks the
argument at (a): at $\alpha = 0$ every class sits on the same centre, $L_2 = 1$, a point's
nearest neighbours need not be same-class, and TwoNN indeed moves there. Dropping the
``before'' hypothesis is symmetric. The two-sided condition is measurable, and is measured
along the real sweep in Appendix~\ref{app:leak}.

\subsection{Support leakage $L_q$}
\label{app:leak}

$L_q$ --- the fraction of points whose first $q$ neighbours are not all in their own class --- is
the precondition of the proposition, and it identifies where a fixed-order estimator is licensed.
Along the intervention on the complete input grid, $L_2$ falls $1.00 \to 0$, reaching zero at
$\alpha = 1.0$ in six seeds and by $\alpha = 1.5$ in all nine. Over the remaining sweep TwoNN
moves by at most $3.2 \times 10^{-6}$ estimator units ($2.1 \times 10^{-7}$ relative) and MLE-ID
at $k = 10$ by at most $9.3 \times 10^{-7}$, while PH-dimension falls by a further factor of
$2.39$--$2.62$: all of TwoNN's motion over the full sweep lies in the leaky stretch. On synthetic
clouds the invariance holds to machine precision ($8.8 \times 10^{-13}$ across a $12.5\times$
change in cluster tightness).
\src{RESULTS\_v6\_4/near\_containment\_exact.csv, RESULTS/v2\_leakage\_*.csv}

\paragraph{Small non-zero leakage.} Practical representations need not reach $L_q = 0$. Taking
each seed's estimate at $\alpha = 8$ as its class-contained plateau, TwoNN's relative deviation
from that plateau rises with $L_2$ --- a median $0.09\%$ for $L_2 \leq 0.01$, $0.93\%$ in
$(0.01, 0.05]$, $3.82\%$ in $(0.05, 0.25]$ and $15.87\%$ above $0.25$ --- but leakage does not
determine the deviation and no tolerance is claimed. At $L_2 = 0.0019$ one seed moves by $0.000$
units and another by $0.013$; at $L_2 = 0.0076$ a third moves by $0.132$. Only $L_q = 0$ at both
endpoints forces the estimate to be exactly unchanged.
\src{RESULTS\_v6\_4/near\_containment\_bands.csv}

$L_q$ is a condition for the invariance argument in the fixed-order family. It is not a general
measure of estimator error, and nothing here uses it as one: a spanning estimator's support
crosses between classes however local the first $q$ neighbours are.

\subsection{The mixture model of PH-dimension}
\label{app:mixture}

Derivation and validation for the closed form of \S\ref{sec:why}. Throughout,
$E_\eta(n) = \sum_{e \in \mathrm{MST}(X_n)} |e|^\eta$ on an $n$-point subsample and
$\hat d = \eta/(1 - s)$ with $s$ the fitted slope of $\log E_\eta$ against $\log n$; the
estimator convention is $\eta = 1$.
\src{RESULTS/v3\_mixture\_grid.csv, v3\_mixture\_summary.txt}

\paragraph{Assumptions.} (i) The global MST connects each component internally and links the
resulting $K$ componentwise trees with exactly $K - 1$ cross-component edges. This is an
assumption about the cloud, not a property of every MST on labelled points; measured on the grid below, the cross-edge count over $K - 1$ has
median $1.00$ for $\gamma \geq 4$. (ii) A subsample of size $n$ represents every component
(${\sim}n/K$ points each). (iii) Within-component MST energy follows the asymptotic Steele
scaling $E_{\mathrm{w}}(n) \sim C_d\,\sigma^\eta K^{\eta/d} n^{1-\eta/d}$. (iv) The
connector contribution $E_{\mathrm{b}}(n) \approx R^\eta B_K$ is approximately constant
over the fitting window. Fitted log-log slopes across the grid support (iii) and (iv):
$E_{\mathrm{w}}$ gives $+0.66/+0.85/+0.93$ at $d = 2/5/8$ against asymptotes
$0.50/0.80/0.875$ (the excess is the usual pre-asymptotic MST bias), and $E_{\mathrm{b}}$
gives $-0.00$ to $-0.01$.

\paragraph{The closed form.} With $u(n) = E_{\mathrm{b}}/E_{\mathrm{w}}$, the local slope of
$\log E_\eta$ is $s = (1 - \eta/d)/(1 + u)$, so
\[
\hat d \;=\; \frac{\eta\,(1 + u)}{u + \eta/d} ,
\qquad
\hat d \xrightarrow{\,u \to 0\,} d, \qquad \hat d \xrightarrow{\,u \to \infty\,} \eta ,
\]
and substituting the two energy laws,
\[
u \;\sim\; \frac{B_K}{C_d K}\; \gamma^{\eta}\; m^{-(1 - \eta/d)} ,
\]
which derives the form of the collapse variable used above and predicts its exponents.

\paragraph{Validation on the real clouds.} Assumption (i) is measurable on the activations
themselves, so the whole account is checked there rather than only on synthetic mixtures. For
each of the nine primary seeds and each swept $\alpha$, the MST of every subsample the estimator
fits is split into within-class and cross-class edges, the cross-class edges are counted, and the
closed form is evaluated with $u$ measured at the window midpoint. The within-class dimension it
needs is taken from the collapsed state $\alpha = 0$, where the centroid configuration
contributes nothing.

\begin{table}[htbp]
\centering\small
\caption{The separated-mixture account on real converged activations, complete input grid,
medians over nine seeds.
The closed form assumes exactly $K - 1 = 22$ cross-class MST edges (all 23 classes). Its
applicability is assessed with a 5\% tolerance on the measured count, the mean over the five
draws at the middle subsample size ($n = 315$, where every class is represented): the
criterion is met in every seed for $\alpha \geq 1$, in 2 of 9 seeds at $\alpha = 0.75$, and in
none below. Every column is the median of per-seed values, so the residual (fitted minus closed
form) need not equal the difference of the displayed medians. \src{RESULTS\_v6\_8/real\_mst\_summary.csv}}
\label{tab:realmst}
\setlength{\tabcolsep}{5pt}
\begin{tabular}{lrrrrr}
\toprule
$\alpha$ & $u$ & cross edges / $(K{-}1)$ & fitted $\hat d$ & closed form & residual \\
\midrule
$0$ & $40.19$ & $13.96$ & $15.48$ & --- & --- \\
$0.5$ & $0.20$ & $2.07$ & $9.12$ & --- & --- \\
$\mathbf{1}$ & $0.16$ & $\mathbf{1.04}$ & $\mathbf{5.17}$ & $\mathbf{5.17}$ & $\mathbf{-0.06}$ \\
$2$ & $0.32$ & $1.00$ & $3.03$ & $3.39$ & $-0.35$ \\
$8$ & $1.52$ & $1.00$ & $1.49$ & $1.59$ & $-0.10$ \\
\bottomrule
\end{tabular}
\end{table}

The selection rule is stated rather than tuned: the closed form is compared only where the
measured cross-edge count is within 5\% of $K - 1$, which is $\alpha \geq 1$ for every seed. Over
that region the residual between the fitted and closed-form values has median $-0.21$ estimator
units, seed range $-0.46$ to $+0.13$, on fitted values between $1.5$ and $5.2$. Below
$\alpha = 0.5$ the MST needs $1.9$ to $14.1$ times $K - 1$ cross-class edges, assumption (i) is
false, and the closed form is not applied. The recorded representation $\alpha = 1$ sits inside
the valid region.

\paragraph{Check on synthetic mixtures.} The same closed form was checked across a grid of
$d \in \{2,5,8\}$, $K \in \{8,23\}$, $m \in \{8,\dots,64\}$, $\gamma \in \{0.5,\dots,16\}$ and 2
seeds (288 mixtures), matching the estimator's output at $R^2 = 0.916$ with $u$ measured from the
same mixtures. Because $u$ is measured rather than predicted, this tests the functional form with
a measured input, not a parameter-free prediction. The most-collapsed cells ($\gamma = 16$,
$m = 8$) read a median $\hat d = 1.09$ against the predicted floor $1.0$. The $u$-law, fitted
freely as $u = c\,\gamma^{a} m^{-b}$, gives $a = 1.00$ at every $d$ (theory: $a = \eta = 1$) and
$b = 0.50/0.70/0.75$ at $d = 2/5/8$ against asymptotes $0.50/0.80/0.88$. The derivation is
asymptotic and heuristic.

\paragraph{The subsampling schedule is not the artifact.} Re-fitting the slope on the converged
primary-experiment activations under four subsample schedules: random (the estimator's own) reads
$4.1$, class-balanced $3.8$, and fixed-$K$-varying-$m$ $3.6$, the same fall, because the
$m$-dependence of the mixture energy carries the collapse. Fixed-$m$-varying-$K$ reads $114$,
diverging as $E_\eta(n) \approx A n^{1-\eta/d} + B$ predicts when the sweep is along $K$. At
initialisation all four agree ($20.6$--$23.5$). \src{RESULTS/v3\_stratified.csv}

\subsection{GRIDE: the forced-leakage order and the measured crossover}
\label{app:b1}

GRIDE~\citep{gride2022} at order $n_1$ uses $\mu = r_{n_2}/r_{n_1}$ with $n_2 = 2n_1$; at
$(n_1, n_2) = (1, 2)$ its likelihood is the Pareto density TwoNN is built on. Varying $n_1$
therefore moves one estimator's support from local to spanning, which is the support account of
\S\ref{sec:why} in a single family.
\src{RESULTS/b1\_gride\_*.csv, RESULTS\_v6\_4/gride\_*.csv}

The estimator was verified first: at $n_1 = 1$ it reproduces TwoNN on unclustered clouds of known
dimension and recovers known $d$ at small orders (max error $0.08$--$0.84$ for $n_1 \leq 8$). One
check failed on the raw curve and shapes the analysis: on an \emph{unclustered} 256-point cloud
the estimate drifts $5.09 \to 3.29$ as $n_1$ goes $1 \to 64$, because a neighbourhood of order
$n_1$ stops being local as $n_1$ approaches $n$, and reading that drift as clustering would be
the error this paper is about. Everything below therefore reports the ratio to a matched
unclustered cloud (same point count, same class-conditional dimension, same seed); a control
ratio of two independent unclustered clouds is flat to $0.09$.

\paragraph{The forced-leakage order.} A class holding $m$ points \emph{including the query}
offers the query at most $m - 1$ same-class neighbours, and GRIDE at order $n_1$ reaches through
neighbour $2n_1$. Leakage is forced once $2n_1 > m - 1$, that is from
$n_1 = \lceil m/2 \rceil$. For even $m$ this differs from $n_1 > m/2$, and real clouds have
unequal class sizes, so the threshold is computed per class. It is a counting bound on where the
containment condition \emph{must} fail, so the lemma no longer guarantees invariance; it does not
predict where an estimator response begins. The order grid is
$n_1 = 1, \dots, 24$ rather than powers of two, so a measured crossover is not quantised to it.

\begin{table}[htbp]
\centering\small
\caption{Counting bound against measurement. ``First leakage'' is the smallest order at which any
point's $2n_1$ neighbours leave its class; ``response crossover'' is the smallest order at which
the paired clustered/unclustered ratio has halved. Real rows: 9 primary seeds, converged clouds.
On the 400-point subsample class sizes are unequal and leakage begins at the bound of the
\emph{smallest} class, which a single global $m$ does not predict. On synthetic mixtures at
$m = 8, 16, 32$ the bound is $4, 8, 16$, the first leakage is measured at exactly those orders,
and the response crosses at $4, 7, 13$. \src{RESULTS\_v6\_4/gride\_real\_crossover\_dense.csv,
gride\_synth\_crossover\_dense.csv}}
\label{tab:gride}
\setlength{\tabcolsep}{5pt}
\begin{tabular}{lrrr}
\toprule
real population & class sizes $m$ & forced order $\lceil m/2 \rceil$ & first leakage \\
\midrule
complete grid ($n = 529$) & exactly 23 & exactly 12 & \textbf{12} \\
400-point subsample & 13--21 & 7--11 & \textbf{7} \\
\bottomrule
\end{tabular}
\end{table}

In the tested synthetic cases the response crossover, defined as the order at which the paired
ratio has halved, falls at or before the counting bound ($4, 7, 13$ against $4, 8, 16$), because a
neighbourhood approaching the class size already sees a bounded cluster and the estimate departs
from its unclustered counterpart before same-class neighbours strictly run out. The raw ratio
also rebounds above $1$ past the crossover: once the neighbourhood spans several classes the
estimator reports the arrangement of centroids, which is higher-dimensional than the classes
themselves. The full order sweep is in the supplement. This experiment supports the support
interpretation.

\section{Separation, centroid rank, and group structure}
\label{app:scopepart}\label{app:dissoc}

Are these estimators reading the group structure the representation acquires, or generic
separation? Synthetic clouds pair a centroid arrangement, centred and scaled to a common RMS
size, with within-class manifolds of one fixed construction ($K = 23$, $m = 17$, within-class
$d = 5$, 8 seeds), compared at matched realised silhouette $0.5$. Seven families were built; the
single-frequency circle never reaches silhouette $0.5$ (maximum $0.23$) and is omitted, leaving
six. Each family and seed is an independent random draw: the permuted and phase-shifted Fourier
families are not the identical cloud relabelled or rotated, but new draws of the same
construction. \src{RESULTS/v3\_dissociate.csv, v3\_dissociate\_summary.csv}

\begin{table}[htbp]
\centering\small
\caption{Estimators on synthetic clouds at matched realised silhouette $0.5$ (median over 8 seeds).
PH-dimension, TwoNN, effective rank and the $H_1$ statistics are computed on the full cloud;
the equivariance order parameter~\citep{symmetry2026} is computed on the centroid matrix and is
undefined on the simplex, whose kernel has zero variance off the diagonal.}
\setlength{\tabcolsep}{4pt}
\begin{tabular}{lrrrrrr}
\toprule
family & PH-dim & TwoNN & eff.\ rank & max $H_1$ & total $H_1$ & equiv $R^2$ \\
\midrule
fourier3 & $3.04$ & $4.59$ & $8.4$ & $0.148$ & $4.11$ & $1.000$ \\
fourier3, correspondence permuted & $3.04$ & $4.72$ & $8.5$ & $0.185$ & $4.67$ & $\mathbf{0.025}$ \\
fourier3, phases re-drawn (isometry) & $3.06$ & $4.61$ & $8.3$ & $0.170$ & $3.69$ & $1.000$ \\
random, rank-matched (6) & $2.95$ & $4.65$ & $7.0$ & $0.056$ & $1.85$ & $0.035$ \\
random, full rank & $3.09$ & $4.54$ & $21.1$ & $0.059$ & $3.44$ & $0.043$ \\
simplex (ETF) & $3.14$ & $4.65$ & $24.0$ & $0.060$ & $4.15$ & undef. \\
\bottomrule
\end{tabular}
\end{table}

PH-dimension varies little across arrangements ($2.95$--$3.14$). Effective rank, computed on the
full cloud and so including residual variation, responds to the \emph{rank} of the centroid
configuration ($8.4$ Fourier $\approx 7.0$ rank-matched random, against $21$--$24$ full-rank and
simplex), and maximum $H_1$ persistence is $2.5$--$3.3\times$ larger on the Fourier families,
whose centroids lie on a torus that really contains loops. Permuting the class-to-centroid
correspondence leaves PH-dimension, TwoNN and effective rank nearly unchanged while the
equivariance order parameter collapses $1.00 \to 0.025$. The $H_1$ statistics differ by up to
$27\%$ between the Fourier rows, including the isometric phase re-draw, which is the
draw-to-draw variation of these statistics rather than a response to correspondence. Only that order parameter identifies the class-to-group
correspondence, so the four properties are distinct measurement targets in this control.

\section{Reproducibility and code availability}
\label{app:repropart}

\subsection{Code, data, and measurement specification}
\label{app:dc}
\label{app:repro}

\paragraph{Availability.} The public code release,
\begin{center}\url{https://github.com/FelixBaastadBerg/grokking-centroid-audit},\end{center}
contains all training and
analysis code, an environment lockfile with exact package versions, all result CSVs, the scripts
that regenerate every figure and the CSV behind every table, an automated check that recomputes the
headline numbers and fails on any mismatch, and a README mapping each figure and table to its
script and output file. It also holds the complete run manifest and estimator battery, exhaustive
construction variants, the within-class corpus statistics, and large per-seed raw tables. The
README records package versions and approximate analysis runtimes, and marks as unavailable
anything the logs do not establish, including the hardware and the library version used for the
Transformer reimplementation; training and analysis were run on different machines.

\paragraph{Measurement specification.} The grokking rule, the $t_{\text{grok}}$ definition and the
recombination grid's fixed checkpoint indices are stated in Appendices~\ref{app:setup}
and~\ref{app:c1}; trace normalisation is one global scale factor to which the headline statistics
are invariant. The PH-dimension subsample schedule differs by population: 11 sizes from 80 to 400
on the 400-point clouds, from 105 to 525 in steps of 42 on the complete grid, and the $[200, 1000]$ schedule of
\citet{birdal2021intrinsic} on the 7916-point Transformer cloud. In every case the subsample
random stream is seeded identically across the clouds being compared, and re-fitting the primary
result under four alternative schedules leaves the fall intact (Appendix~\ref{app:mixture}).

\end{document}